\documentclass[10pt,twocolumn,letterpaper]{article}

\usepackage[pagenumbers]{cvpr} %

\newif\ifshowauthornotes
\showauthornotesfalse

\newif\ifshowsamnotes
\showsamnotesfalse

\newif\ifshowstepnotes
\showstepnotesfalse

\newif\ifshowreviewbar
\showreviewbarfalse

\usepackage{xspace}
\usepackage{placeins}
\usepackage{multirow}
\newcommand{\panel}[3][0pt]{\multirow{#2}{*}[#1]{\rotatebox[origin=c]{90}{\emph{#3}}}}
\usepackage{needspace}
\usepackage{cuted}
\usepackage{caption}
\usepackage{pgfplots}
\usepackage[outline]{contour}\contourlength{0.9pt} %
\usepgfplotslibrary{groupplots}
\usetikzlibrary{arrows.meta,backgrounds,calc,fit,positioning}
\pgfplotsset{compat=1.18}

\definecolor{ftorange}{HTML}{BE7059}
\definecolor{ftgray}{HTML}{6D777B}
\definecolor{ftblue}{RGB}{53,125,189}
\definecolor{ftteal}{HTML}{237F83}
\definecolor{ftobs}{RGB}{101,165,168}
\definecolor{ftfut}{RGB}{206,148,130}
\definecolor{ftpurple}{RGB}{117,92,171}
\definecolor{ftlight}{RGB}{244,247,250}
\definecolor{ftenc}{HTML}{557486}
\definecolor{ftencpale}{HTML}{EFF3F5}
\definecolor{ftqpale}{HTML}{EAF4F2}
\definecolor{ftfuture}{HTML}{F4F5F5}
\tikzset{
    ftflow/.style={->, >={Stealth[length=4pt]}, draw=ftgray, line width=0.6pt},
    ftblock/.style={draw=#1, fill=#1!8, rounded corners=2pt, line width=0.6pt,
                    minimum height=0.62cm, align=center, inner sep=3pt},
    ftblock/.default=ftenc,
    ftframe/.style={draw=ftenc, fill=ftencpale, line width=0.5pt},
    ftlabel/.style={align=left, inner sep=1pt},
}
\pgfplotsset{
    ftplot/.style={grid=major, grid style={ftgray!15, line width=0.3pt},
        axis line style={ftgray!70}, tick style={ftgray!70},
        tick label style={font=\scriptsize, /pgf/number format/assume math mode=true}, label style={font=\footnotesize},
        title style={font=\footnotesize}, legend style={font=\footnotesize, draw=none, fill=none},
        every axis plot/.append style={line width=0.9pt, mark size=1.4pt}},
    ftbaseA/.style={color=ftgray, mark=square*},
    ftbaseB/.style={color=ftenc!75, mark=triangle*},
    ftbaseC/.style={color=ftgray!50, mark=diamond*},
    ftours/.style={color=ftblue, mark=*, line width=1.3pt},
}

\AtEndPreamble{%
    \crefname{suppsec}{Supp.\ Sec.}{Supp.\ Secs.}\Crefname{suppsec}{Supp.\ Sec.}{Supp.\ Secs.}%
    \crefname{suppfig}{Supp.\ Fig.}{Supp.\ Figs.}\Crefname{suppfig}{Supp.\ Fig.}{Supp.\ Figs.}%
    \crefname{supptab}{Supp.\ Tab.}{Supp.\ Tabs.}\Crefname{supptab}{Supp.\ Tab.}{Supp.\ Tabs.}}
\newcommand{\method}{Aion\xspace}
\newcommand{\fst}[1]{{\setlength{\fboxsep}{0.9pt}\colorbox{ftobs!38}{\textbf{#1}}}}
\newcommand{\snd}[1]{{\setlength{\fboxsep}{0.9pt}\colorbox{ftobs!20}{#1}}}

\usepackage{stfloats} %

\definecolor{cvprblue}{rgb}{0.21,0.49,0.74}
\usepackage[pagebackref,breaklinks,colorlinks,allcolors=cvprblue]{hyperref}

\def\confName{CVPR}
\def\confYear{2027}

\title{\texorpdfstring{\raisebox{-0.12em}{\includegraphics[height=0.95em,trim=8 14 8 14,clip]{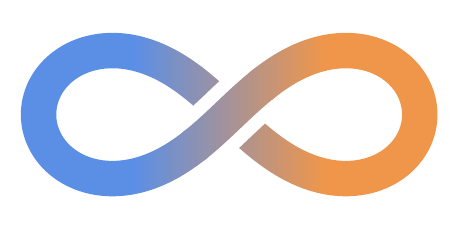}}\hspace{0.25em}}{}Aion: Unified 4D Reconstruction, Tracking, and Forecasting\texorpdfstring{\\}{ } in Continuous Time}

\author{
Samuel Li$^{1}$ \quad Jiezhi (Stephen) Yang$^{1}$ \quad Pujith Kachana$^{1}$ \quad Zhengqing Wang$^{1,2}$ \\
Saurabh Nair$^{1}$ \quad Prajwal Chidananda$^{1}$ \quad Yasutaka Furukawa$^{1,2}$ \quad Matthew Brown$^{1}$ \\[4pt]
$^{1}$Wayve \qquad $^{2}$Simon Fraser University \\
\url{https://aion-4d.github.io}
}

\newif\ifsupprefsonly\supprefsonlyfalse %

\hypersetup{pdftitle={Aion: Unified 4D Reconstruction, Tracking, and Forecasting in Continuous Time},pdfauthor={Samuel Li, Jiezhi Yang, Pujith Kachana, Zhengqing Wang, Saurabh Nair, Prajwal Chidananda, Yasutaka Furukawa, Matthew Brown}}
\begin{document}
\ifsupprefsonly\let\aionorigcite\cite\renewcommand{\cite}[2][]{\unskip}\fi %
\maketitle
{\setlength{\stripsep}{-10pt}\definecolor{aionIn}{HTML}{A35A2E}\definecolor{aionBetween}{HTML}{A7ADB7}\definecolor{aionFc}{HTML}{F0964A}\definecolor{aionFcHalf}{HTML}{F6C8A0}
\definecolor{aionTrPast}{HTML}{4A7FDC}\definecolor{aionTrFut}{HTML}{F2B630}\definecolor{aionCam}{HTML}{5B8FE6}
\DeclareRobustCommand{\aionDot}[1]{\tikz[baseline=-0.6ex]{\fill[#1] (0,0) circle (0.45ex);}}
\DeclareRobustCommand{\aionIconTrPast}{\tikz[baseline=-0.6ex]{\draw[aionTrPast, line width=0.9pt, line cap=round] (0,0) -- (1.6ex,0);}}
\DeclareRobustCommand{\aionIconTrFut}{\tikz[baseline=-0.6ex]{\draw[aionTrFut, line width=0.9pt, dash pattern=on 0.35ex off 0.3ex] (0,0) -- (1.6ex,0);}}
\DeclareRobustCommand{\aionIconCam}{\tikz[baseline=-0.6ex, line join=round, line width=0.45pt]{\filldraw[draw=aionCam, fill=aionCam!20] (-0.6ex,-0.7ex) -- (0.35ex,-0.85ex) -- (0.6ex,-0.3ex) -- (-0.35ex,-0.15ex) -- cycle; \draw[aionCam] (-0.6ex,-0.7ex) -- (0,0.75ex) -- (0.35ex,-0.85ex) (0.6ex,-0.3ex) -- (0,0.75ex) -- (-0.35ex,-0.15ex); \fill[aionCam] (0,0.75ex) circle (0.2ex);}}
\begin{strip}
    \centering
        \includegraphics[width=0.92\textwidth]{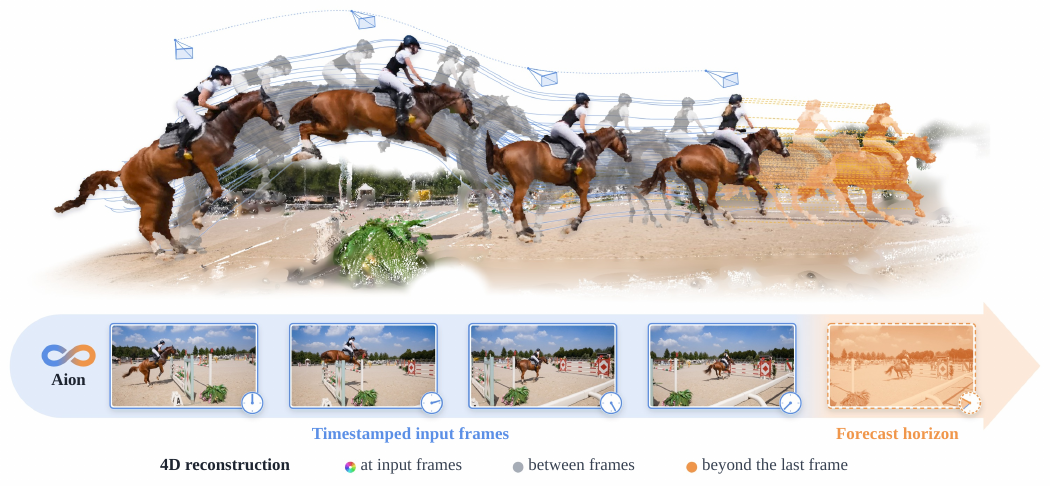}%
    
    \captionsetup{hypcap=false}
    \captionof{figure}{\textbf{\method reconstructs, tracks, and forecasts a dynamic scene in continuous time.} Encoded from a timestamped video, one global 4D representation is queried at the input frames, between them, and beyond the last frame, yielding geometry, cameras, and 3D tracks.}
    \label{fig:overview}
\vspace{25pt}%
\end{strip}
}%
\begin{abstract}
The world evolves continuously, yet geometry foundation models reconstruct it only at the instants their input frames were captured, leaving the motion between and beyond them unmodeled.
We present \method, which encodes timestamped RGB frames into a global, continuous-time 4D scene representation.
Queried at, between, or beyond the input frames, it locates any observed point at any time by modeling camera and object motion.
Trained only on public data, it achieves state-of-the-art 3D tracking, video depth, and camera pose at the input frames, up to scale and in meters.
Queried between frames, it learns directly from asynchronous sensor measurements such as LiDAR, and tracks sparsely encoded videos of thousands of frames more accurately and faster than dedicated long-video trackers.
Queried beyond the last frame, it forecasts metric 3D tracks, outperforming the strongest baselines by about 30\%.
\end{abstract}

\section{Introduction}
\label{sec:intro}
\definecolor{aionTrPast}{HTML}{4A7FDC}\definecolor{aionTrFut}{HTML}{F2B630}
\DeclareRobustCommand{\aionIconTrPast}{\tikz[baseline=-0.6ex]{\draw[aionTrPast, line width=0.9pt, line cap=round] (0,0) -- (1.6ex,0);}}
\DeclareRobustCommand{\aionIconTrFut}{\tikz[baseline=-0.6ex]{\draw[aionTrFut, line width=0.9pt, dash pattern=on 0.35ex off 0.3ex] (0,0) -- (1.6ex,0);}}
\begin{figure*}[t]
    \centering
    \definecolor{qualTr}{HTML}{4A7FDC}\definecolor{qualFc}{HTML}{F0964A}%
    \begin{tikzpicture}[font=\footnotesize, inner sep=0pt]
        \node[anchor=south west] (img) at (0,0) {\includegraphics[width=\linewidth, trim=0 0 0 74, clip]{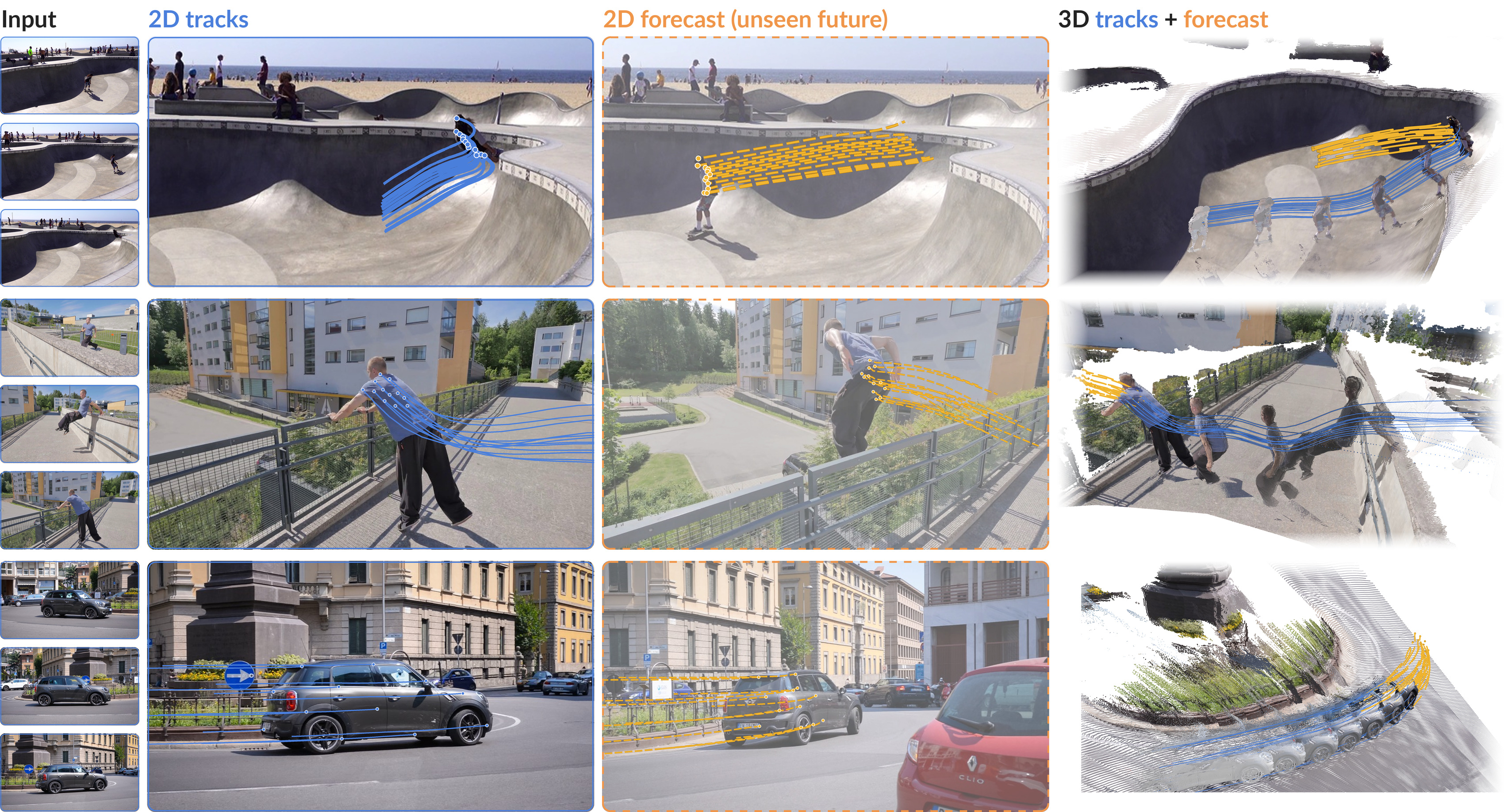}};
        \foreach \x/\t in {0.0018/{Input}, 0.0991/{\textcolor{qualTr}{2D tracks}}, 0.4015/{\textcolor{qualFc}{2D forecast (unseen future)}}, 0.7041/{3D \textcolor{qualTr}{tracks} + \textcolor{qualFc}{forecast}}}
            \node[anchor=base west] at ($(img.north west)+(\x\linewidth,3pt)$) {\t};
    \end{tikzpicture}
    \caption{\textbf{3D tracking and forecasting in the wild.}
    \method tracks points up to the last observed frame~(blue) and forecasts them~(orange), shown on a future frame withheld from the model; the 3D column shows both within its 4D reconstruction.
    The forecasts follow the skater turning in the bowl (top), the runner vaulting the railing (middle), and the car curving through the roundabout (bottom).}
    \label{fig:qualitative}
\end{figure*}

Embodied agents need to understand the metric 3D geometry and motion of the dynamic world around them and anticipate how both will evolve.
Geometry foundation models (GFMs) recover camera poses and 3D structure in a single forward pass~\cite{wang2025vggt,wang2026vggtomega,wang2025pi3}, and increasingly handle dynamic scenes~\cite{karhade2025any4d,sucar2026vdpm,zhang2026d4rt}.
Yet they model a continuously evolving world only at discrete input frames.
Many reconstruct moving objects independently in each frame~\cite{wang2025vggt,wang2025pi3,wang2026vggtomega}, and even those that track points across frames~\cite{zhang2026d4rt,xiao2025spatialtrackerv2,feng2025st4rtrack,luo2026fourrc} leave the motion between and beyond them unmodeled.

We present \method, a GFM that models the scene in continuous time rather than the frames that observe it (\cref{fig:overview}).
\method encodes the frames and their timestamps once into a global 4D scene representation and decodes independent queries at real-valued times rather than frame indices.
To locate any observed point at any time, \method implicitly accounts for continuous camera and object motion.
Reconstruction, tracking, and forecasting thus become queries to the same representation.
\method also decodes densely from sparsely encoded frames, allowing cost to scale with how much the scene changes rather than with video length.

No dataset provides dense ground truth at arbitrary times, so \method learns from many sparse sources, each supervised only at the times it measures (\cref{sec:training}).
Among them, depth sensors, the main source of real-world metric 3D data, sample the moving scene on their own clocks.
Other GFMs must first correct and filter such data, which for moving objects requires the very motion to be estimated.
They therefore rely largely on synthetic data and on structure-from-motion, which recovers only static, scale-free geometry and fails under fast motion or poor visibility.
\method instead learns from sensor measurements as recorded, so its supervision scales directly with the data collected.
Trained only on public data, \method is evaluated in three settings (\cref{fig:qualitative}):
\begin{itemize}
    \item \emph{At input frames:} achieving state-of-the-art 3D tracking, video depth, and camera pose up to scale and in meters.
    \item \emph{Between input frames:} reconstructing depth along any ray at any time, and tracking long videos more accurately and faster than dedicated methods.
    \item \emph{Beyond the last frame:} forecasting metric 3D tracks with about 30\% lower error than the strongest baselines.
\end{itemize}

\section{Related Work}
\label{sec:related}

\begin{figure*}[t]
    \centering
    \includegraphics[width=\textwidth]{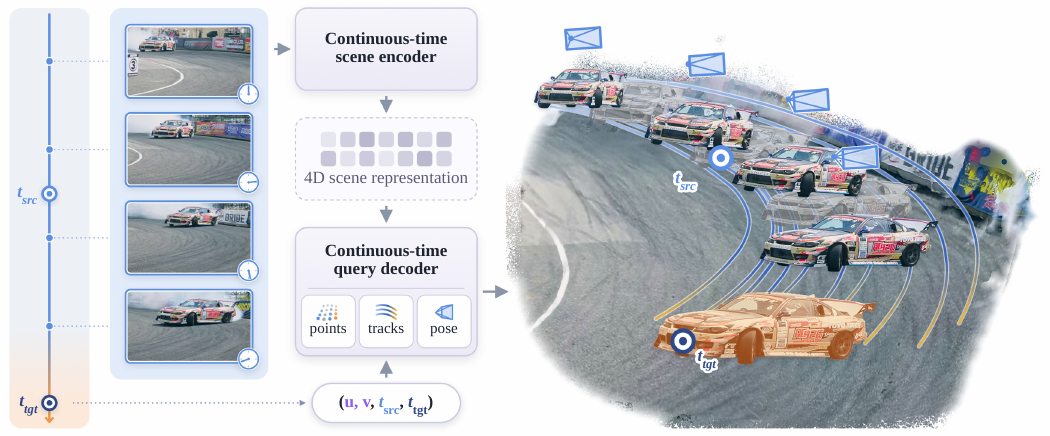}

    \caption{\textbf{Encode once, query any point at any time.} Timestamped frames are encoded into a global 4D scene representation. Each query $(u,v,t_{\mathrm{src}},t_{\mathrm{tgt}})$ is decoded independently into the 3D position at $t_{\mathrm{tgt}}$ of the point seen at $(u,v)$ at $t_{\mathrm{src}}$, so depth, tracks, and forecasts differ only in query times. On the right, a point queried at $t_{\mathrm{src}}$, between two input frames, is forecast to the orange car at a future $t_{\mathrm{tgt}}$.}
    \label{fig:architecture}
\end{figure*}

\paragraph{3D and 4D geometry foundation models.}
DUSt3R and VGGT learn feed-forward reconstruction from image collections~\cite{wang2024dust3r,wang2025vggt}, and subsequent models improve multiview consistency, metric scale, geometric conditioning, rig structure, and pose estimation~\cite{wang2025pi3,lin2025da3,wang2025moge2,keetha2025mapanything,li2025rig3r,wang2026lapose,wang2026vggtomega}.
Dynamic extensions use test-time optimization~\cite{li2024megasam}, dynamic and metric 4D point maps~\cite{sucar2026vdpm,karhade2025any4d}, per-pixel trajectories~\cite{liu2025traceanything}, or joint geometry and motion estimation~\cite{qian2026flow4r,xiao2025spatialtrackerv2,feng2025st4rtrack,jeon2026point4d,jain2026trackeverything,nam2026trackcraft3r}.
Closest to our work, D4RT encodes a video once and decodes independent queries for a point's 3D position at an input frame, in normalized scale~\cite{zhang2026d4rt}, and 4RC similarly queries geometry and motion at input timestamps~\cite{luo2026fourrc}.
\method instead queries and supervises at real-valued times, in metric scale.

\paragraph{Continuous-time reconstruction.}
Neural fields represent dynamic scenes in continuous time, including under asynchronous sensing~\cite{li2021nsff,zhong2024implicit4d,huang2025asyncnerf}, but are optimized per scene.
Uni4R integrates a feed-forward velocity field between frame-indexed point maps, supervised only by the next input frame~\cite{yang2026uni4r}.
LiDAR measures geometry continuously in time, yet pipelines collapse each sweep to one frame time, either by ego-motion compensation, which smears moving objects~\cite{dellenbach2022ct_icp}, or by scene flow~\cite{zhang2025himo}.
GFMs then train on this frame-aligned depth~\cite{wang2026vggtomega} or take it as input~\cite{wang2026lidarvggt}.
\method instead reconstructs any ray at any time from RGB alone and learns from raw returns at native times.

\paragraph{Long-video 3D tracking.}
Lifting 2D tracks with estimated depth remains a strong 3D tracking baseline~\cite{koppula2024tapvid3d,ngo2025delta}, and scales to long videos because 2D trackers such as CoTracker3 run online with a sliding window~\cite{karaev2025cotracker3}.
Feed-forward 3D trackers estimate depth, camera, and motion jointly~\cite{xiao2025spatialtrackerv2,nam2026trackcraft3r} but over a bounded window, so long videos are handled in chunks: Point4D chains 3D queries across overlapping chunks~\cite{jeon2026point4d}, and TrackEverything de-duplicates a 3D scene representation across sliding windows~\cite{jain2026trackeverything}.
All of these process every frame.
\method instead encodes a sparse subset of the sequence once and decodes tracks at every frame, without windows or stitching.

\paragraph{Forecasting 4D geometry.}
Scene-level methods forecast point clouds, occupancy, depth, or radiance fields at fixed future steps~\cite{khurana2023point,ma2024cam4docc,hurtado2024pdcast,yang2024carff}.
Track2Act and MolmoMotion forecast goal-conditioned 2D and language-conditioned 3D point trajectories~\cite{bharadhwaj2024track2act,zhang2026molmomotion}.
MotionForesight adapts a video model to forecast 3D scene flow in the last observed camera~\cite{bharadhwaj2026motionforesight}, and Point4Cast forecasts point maps up to ten frames ahead and differences them into tracks~\cite{liu2026point4cast}.
\method instead forecasts metric 3D point tracks at real-valued times, within the same model that reconstructs and tracks.

\section{Method}
\label{sec:method}
\begin{figure*}[t]
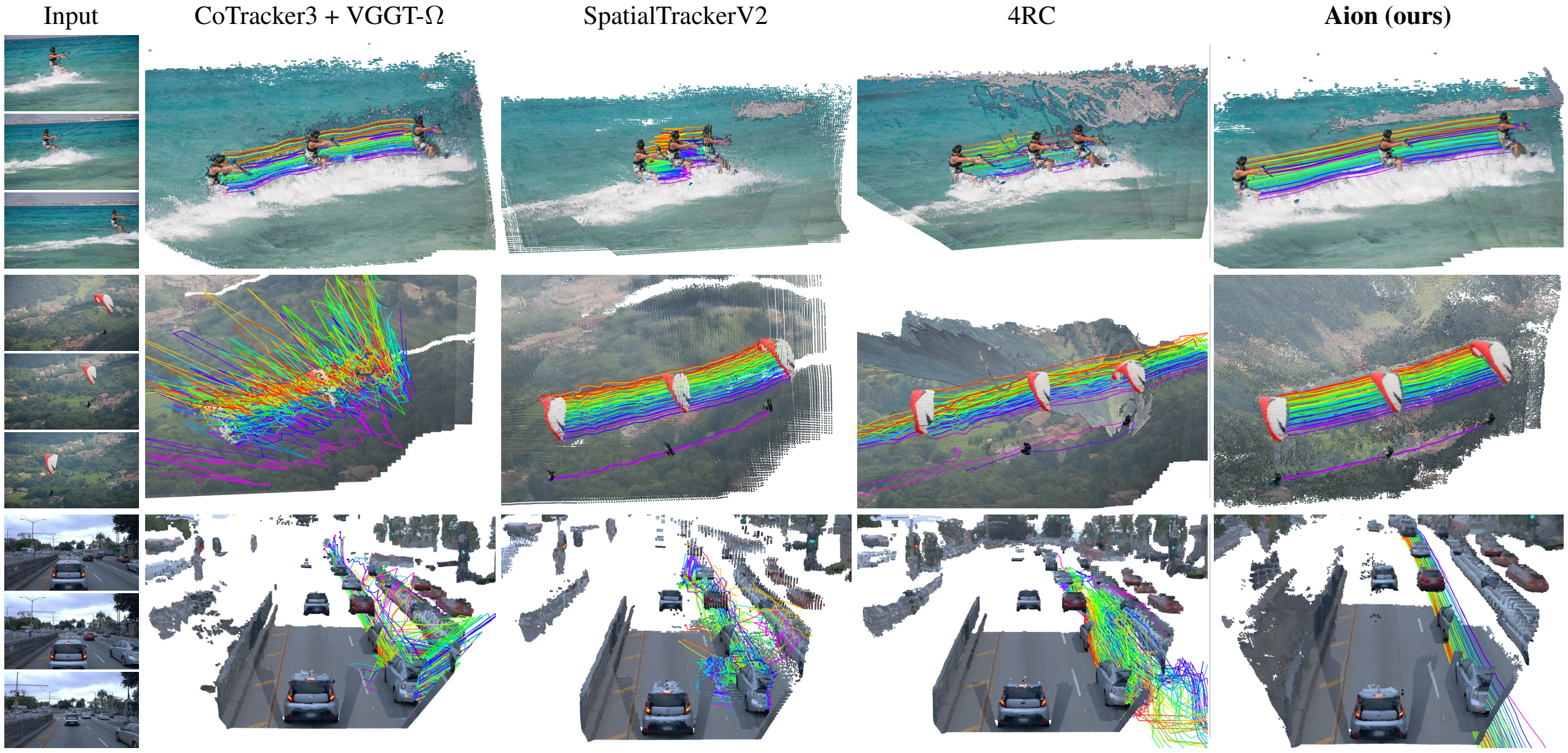

    \centering
    \begin{tikzpicture}[x=1cm,y=1cm,font=\footnotesize]
        \def\rcL{0}      %
        \def\rcI{1.4456} %
        \def\rcW{3.761}  %
        \def\rcH{2.5073} %
        \def\rcG{0.07}   %
        \def\rcT{0.8131} %
        \tikzset{hdr/.style={anchor=base,text height=1.7ex,text depth=0.4ex,inner sep=0}}
        \node[hdr] at ({\rcL+0.5*\rcI},0.12) {Input};
        \foreach \c/\name in {0/{CoTracker3 + VGGT-$\Omega$},1/{SpatialTrackerV2},2/{4RC},3/{\textbf{\method (ours)}}}{
            \node[hdr] at ({\rcL+\rcI+\rcG+\c*(\rcW+\rcG)+0.5*\rcW},0.12) {\name};}
        \foreach \r/\row in {0/kite, 1/glider, 2/drive}{   %
            \pgfmathsetmacro{\rcY}{-\r*(\rcH+\rcG)}
            \foreach \k in {0,1,2}{
                \node[anchor=north west,inner sep=0] at ({\rcL},{\rcY-\k*(\rcT+0.034)})
                    {\includegraphics[width=\rcI cm,height=\rcT cm]{figures/recon/\row_in\k.jpg}};}
            \foreach \c/\m in {0/ct3vo,1/sptv2,2/fourrc,3/ours}{
                \node[anchor=north west,inner sep=0] at ({\rcL+\rcI+\rcG+\c*(\rcW+\rcG)},\rcY)
                    {\includegraphics[width=\rcW cm,height=\rcH cm]{figures/recon/\row_\m.jpg}};}
            \draw[gray!45,line width=0.3pt] ({\rcL+\rcI+0.5*\rcG+3*(\rcW+\rcG)},{\rcY-0.1}) -- ++(0,{-\rcH+0.2});
        }
    \end{tikzpicture}
    \caption{\textbf{Comparison of 4D reconstruction and moving-object tracking.} All methods query the same pixels on the moving object, shown at the first, middle, and last frame and tracked over the full clip. The kite-surfing (top) and paragliding (middle) cameras mostly pan over backgrounds with little usable parallax, and the overtaking car (bottom) is intermittently occluded. Each case requires reasoning about the object's motion over time. The baselines' tracks wobble, tangle, or drift off the object; CoTracker3's, lifted with VGGT-$\Omega$ depth, scatter around the paraglider, and those of SpatialTrackerV2 and 4RC lose coherence through occlusion. \method's follow one smooth path.}
    \label{fig:recon_comparison}
\end{figure*}

\method encodes RGB frames $\mathcal{I}=\{(I_i,t_i)\}_{i=1}^{T}$ with timestamps in seconds into one global, continuous-time scene representation, from which queries at any real-valued time are decoded and supervised (\cref{fig:architecture}).
Frames, queries, and supervision thus share one time axis rather than frame indices.
Times are measured from the last observed frame, so $t=0$ separates the observed past ($t\leq0$) from the future ($t>0$), and forecast horizons are consistent across clip lengths.
We define the queries (\cref{sec:formulation}), the encoder--decoder architecture (\cref{sec:architecture}), and training (\cref{sec:training}).

\subsection{Continuous-Time Queries}
\label{sec:formulation}
A query $q=(u,v,t_{\mathrm{src}},t_{\mathrm{tgt}})$
identifies a scene point by its pixel $(u,v)$ at time $t_{\mathrm{src}}$ and asks where it is at time $t_{\mathrm{tgt}}$.
As in D4RT~\cite{zhang2026d4rt}, queries are decoded independently, but both times are real-valued, so either may fall between or beyond the input frames.
The pixel $(u,v)$ belongs to the camera at time $\min(t_{\mathrm{src}},0)$, and the point's 3D position at $t_{\mathrm{tgt}}$ is expressed in the camera at time $\min(t_{\mathrm{tgt}},0)$.
For a time in the observed past, this is the local camera at that instant, even if no frame was captured then.
For a future time, it is the last observed camera, held fixed, so no query depends on the uncertain future pose.
The output frame thus needs no separate query axis, and camera motion is decoupled into dedicated heads (\cref{sec:architecture}).
Depth, tracks, and forecasts differ only in query times: $t_{\mathrm{src}}=t_{\mathrm{tgt}}$ gives depth, sweeping $t_{\mathrm{tgt}}$ traces a 3D track, and times after $t=0$ extend both into the future.
Because queries are not tied to input frames, \method can encode a long video sparsely and still decode every frame.

\subsection{Model Architecture}
\label{sec:architecture}
\paragraph{Continuous-time scene encoder.}
The encoder alternates frame and global attention~\cite{wang2025vggt} over the patch tokens of all input frames, and the outputs of its final pair of layers form the scene representation.
2D RoPE~\cite{su2024roformer} in frame attention encodes relative image positions, and temporal RoPE in global attention encodes relative time.
Timestamp embeddings added to the tokens encode absolute time, anchoring each frame on the shared time axis (\cref{sec:supp_spacetime}).
\paragraph{Continuous-time query decoder.}
The decoder embeds each query as a token and cross-attends it to the scene representation.
The token combines Fourier features of $(u,v)$, sinusoidal encodings of $t_{\mathrm{src}}$ and $t_{\mathrm{tgt}}$, and, if $t_{\mathrm{src}}$ coincides with an input frame, a local RGB patch around $(u,v)$~\cite{zhang2026d4rt}.
Half of the attention heads apply RoPE in $t_{\mathrm{src}}$ and $(u,v)$ to focus on the queried point, and half in $t_{\mathrm{tgt}}$ alone to focus on the target time, where the point's pixel is unknown.

\paragraph{Query heads.}
Lightweight MLPs read the decoded token.
A point head predicts relative-scale XYZ, image projection, and visibility.
Future tracks, anchored at $t=0$ with the camera held fixed, isolate the point's own motion, which a future displacement head predicts.
A relative-pose head predicts the camera motion between the query times, including future ones (\cref{sec:supp_pose}); we find it helps tracking by explaining global motion.
A confidence head on a detached token copy predicts whether the XYZ error is below a threshold~\cite{wang2025pi3}, so its loss does not affect geometry.

\paragraph{Global camera head.}
A camera head reads the encoder's per-frame camera tokens and predicts each frame's pose relative to the last frame, the shared $t=0$ reference.

\paragraph{Decoupled metric scale.}
Points and camera translations share one arbitrary but consistent scale.
A clip-level scale token, attending to all frames in global attention, predicts a scalar $s$ that maps them to meters, $\hat g=s\,\hat g^{\mathrm{rel}}$.
Scale ambiguity is thus absorbed by $s$, which is learned only from metric samples, while shape is learned from every sample.

\subsection{Training}
\label{sec:training}
\begin{table*}[t]
    \centering
    \caption{\textbf{3D point tracking on TAPVid-3D~\cite{koppula2024tapvid3d}.} Full-length videos, official depth-adaptive thresholds. 3D-AJ: 3D average Jaccard; APD$_{\mathrm{3D}}$: fraction of points within distance thresholds; OA: alignment-independent occlusion accuracy. All methods receive RGB only and use no ground-truth intrinsics. Aligned: official median scaling; metric: no alignment. $^\dagger$Author-reported numbers (no public code) on the first 48 frames of each video, as noted in~\cite{jain2026trackeverything}; not comparable and not ranked. Best shaded dark, second light.}
    \label{tab:tracking}
    \scriptsize
    \begin{tabular*}{\textwidth}{@{\extracolsep{\fill}}cl*{9}{c}@{}}
        \toprule
        & & \multicolumn{3}{c}{Aria Digital Twin} & \multicolumn{3}{c}{DriveTrack} & \multicolumn{3}{c}{Panoptic Studio} \\
        \cmidrule(lr){3-5}\cmidrule(lr){6-8}\cmidrule(lr){9-11}
        & Method & 3D-AJ $\uparrow$ & APD$_{\mathrm{3D}}$ $\uparrow$ & OA $\uparrow$ & 3D-AJ $\uparrow$ & APD$_{\mathrm{3D}}$ $\uparrow$ & OA $\uparrow$ & 3D-AJ $\uparrow$ & APD$_{\mathrm{3D}}$ $\uparrow$ & OA $\uparrow$ \\
        \midrule
        \panel{9}{Aligned} & \textcolor{gray}{D4RT$^\dagger$~\cite{zhang2026d4rt}} & \textcolor{gray}{24.0} & \textcolor{gray}{31.9} & \textcolor{gray}{92.6} & \textcolor{gray}{25.7} & \textcolor{gray}{34.5} & \textcolor{gray}{87.5} & \textcolor{gray}{13.8} & \textcolor{gray}{18.6} & \textcolor{gray}{89.7} \\
         & CoTracker3~\cite{karaev2025cotracker3} + Depth Anything 3~\cite{lin2025da3} & 22.8 & 31.5 & \fst{93.0} & 10.2 & 14.7 & \snd{88.6} & 3.2 & 5.4 & 83.9 \\
         & CoTracker3~\cite{karaev2025cotracker3} + VGGT-$\Omega$~\cite{wang2026vggtomega} & \snd{28.6} & \snd{38.9} & \fst{93.0} & 12.7 & 17.9 & \snd{88.6} & 2.0 & 3.6 & 83.9 \\
         & TrackEverything~\cite{jain2026trackeverything} + Depth Anything 3~\cite{lin2025da3} & 23.2 & 31.9 & \snd{90.5} & 10.0 & 14.5 & 85.3 & 3.2 & 5.4 & 83.0 \\
         & TrackEverything~\cite{jain2026trackeverything} + VGGT-$\Omega$~\cite{wang2026vggtomega} & 26.4 & 35.8 & 89.9 & 10.5 & 15.3 & 85.5 & 1.9 & 3.4 & \fst{86.4} \\
         & SpatialTrackerV2~\cite{xiao2025spatialtrackerv2} & 23.4 & 34.9 & 85.8 & 5.3 & 8.3 & \fst{90.1} & \snd{7.2} & \snd{11.5} & 79.9 \\
         & 4RC~\cite{luo2026fourrc} & 18.0 & 24.7 & 87.2 & \snd{16.1} & \snd{22.0} & 84.9 & 3.6 & 6.5 & 80.3 \\
         & Point4D~\cite{jeon2026point4d} & 13.7 & 24.1 & 70.4 & 1.3 & 2.7 & 73.0 & 2.6 & 4.8 & 80.0 \\
         \cmidrule(l){2-11}
         & \textbf{\method} & \fst{42.3} & \fst{52.8} & 87.4 & \fst{20.9} & \fst{28.8} & 86.5 & \fst{15.7} & \fst{22.5} & \snd{85.6} \\
        \midrule
        \panel{3}{Metric} & CoTracker3~\cite{karaev2025cotracker3} + Depth Anything 3~\cite{lin2025da3} & \snd{9.1} & \snd{13.5} & --- & \snd{4.0} & \snd{6.3} & --- & \snd{0.7} & \snd{1.3} & --- \\
         & TrackEverything~\cite{jain2026trackeverything} + Depth Anything 3~\cite{lin2025da3} & 8.7 & 13.1 & --- & 3.9 & 6.1 & --- & \snd{0.7} & 1.2 & --- \\
         \cmidrule(l){2-11}
         & \textbf{\method} & \fst{45.1} & \fst{57.1} & --- & \fst{11.5} & \fst{17.2} & --- & \fst{5.9} & \fst{9.0} & --- \\
        \bottomrule
    \end{tabular*}
\end{table*}

\begin{table*}[t]
    \centering
    \caption{\textbf{Video depth and camera pose.} AbsRel: absolute relative error; $\delta_1$: fraction within $1.25\times$; ATE: absolute trajectory error; \mbox{RPE-T}/\mbox{RPE-R}: relative translation/rotation error; ATE and RPE-T in meters, RPE-R in degrees. Depth is aligned per sequence by scale and shift, and poses by Sim(3); metric rows align only poses, by SE(3). Sintel~\cite{butler2012sintel} has no metric scale.}
    \label{tab:geometry}
    \scriptsize
    \setlength{\tabcolsep}{2pt}
    \begin{tabular*}{\textwidth}{@{\extracolsep{\fill}}cl*{8}{c}@{}}
        \toprule
        & & \multicolumn{4}{c}{Video depth (AbsRel $\downarrow$ / $\delta_1$ $\uparrow$)} & \multicolumn{4}{c}{Camera pose (ATE / RPE-T / RPE-R $\downarrow$)} \\
        \cmidrule(lr){3-6}\cmidrule(lr){7-10}
        & Method & Sintel & Bonn~\cite{palazzolo2019refusion} & TUM-dynamics~\cite{sturm2012tum} & PD4D~\cite{vanhoorick2024gcd} & Sintel & Bonn & TUM-dynamics & PD4D \\
        \midrule
        \panel{9}{Aligned} & $\pi^3$~\cite{wang2025pi3} & .205 / .737 & .037 / \snd{.986} & \fst{.048} / \fst{.969} & \snd{.037} / \snd{.976} & \snd{.074} / .0397 / .291 & .011 / .0063 / .300 & .014 / \snd{.0089} / .311 & .047 / .0249 / .064 \\
                  & Depth Anything 3~\cite{lin2025da3} & .208 / .708 & .042 / .982 & .099 / .933 & .060 / .957 & .135 / .0382 / .367 & .010 / .0046 / \snd{.288} & .016 / .0100 / .311 & .034 / \snd{.0152} / .052 \\
                  & VGGT-$\Omega$~\cite{wang2026vggtomega} & .194 / .649 & .109 / .939 & .143 / .927 & .046 / .959 & .084 / \snd{.0332} / \snd{.225} & \snd{.009} / \snd{.0043} / .290 & \snd{.011} / .0097 / .317 & \snd{.026} / \fst{.0145} / \fst{.037} \\
                  & SpatialTrackerV2~\cite{xiao2025spatialtrackerv2} & \snd{.135} / \snd{.811} & \snd{.034} / .984 & .066 / .960 & .057 / .956 & .118 / .0408 / .453 & .010 / .0070 / .292 & .012 / .0100 / \snd{.303} & .153 / .0523 / .074 \\
                  & Any4D~\cite{karhade2025any4d} & .234 / .667 & .045 / .983 & .104 / .937 & .086 / .953 & .210 / .1192 / 3.410 & .030 / .0164 / .516 & .030 / .0237 / .448 & .223 / .0956 / .134 \\
                  & V-DPM~\cite{sucar2026vdpm} & .209 / .680 & .042 / \snd{.986} & .073 / .945 & .084 / .912 & .137 / .0518 / .444 & .021 / .0074 / .300 & .024 / .0115 / .326 & .164 / .0663 / .101 \\
                  & 4RC~\cite{luo2026fourrc} & .260 / .669 & .041 / .983 & .083 / .941 & .061 / .936 & .136 / .0579 / .420 & \snd{.009} / \fst{.0039} / .289 & \snd{.011} / \snd{.0089} / .316 & .067 / .0240 / .092 \\
                  & Point4D~\cite{jeon2026point4d} & .182 / .731 & .042 / .984 & .113 / .946 & .074 / .928 & .165 / .0745 / .588 & .019 / .0065 / .328 & .056 / .0206 / .452 & .380 / .2886 / .258 \\
         \cmidrule(l){2-10}
                  & \textbf{\method} & \fst{.128} / \fst{.833} & \fst{.030} / \fst{.988} & \snd{.060} / \snd{.961} & \fst{.035} / \fst{.977} & \fst{.036} / \fst{.0180} / \fst{.133} & \fst{.008} / \fst{.0039} / \fst{.286} & \fst{.008} / \fst{.0065} / \fst{.292} & \fst{.025} / .0221 / \snd{.043} \\
        \midrule
        \panel{3}{Metric} & Depth Anything 3~\cite{lin2025da3} & --- & \snd{.112} / \snd{.938} & \snd{.119} / \snd{.924} & \snd{.149} / \snd{.837} & --- & \snd{.011} / \snd{.0048} / \snd{.288} & \snd{.032} / \snd{.0087} / \snd{.311} & \snd{.786} / \snd{.0586} / \snd{.052} \\
                  & Any4D~\cite{karhade2025any4d} & --- & .434 / .026 & .411 / .133 & .355 / .205 & --- & .055 / .0319 / .516 & .074 / .0315 / .448 & 1.783 / .1775 / .134 \\
         \cmidrule(l){2-10}
                  & \textbf{\method} & --- & \fst{.061} / \fst{.964} & \fst{.080} / \fst{.958} & \fst{.042} / \fst{.977} & --- & \fst{.010} / \fst{.0038} / \fst{.286} & \fst{.013} / \fst{.0065} / \fst{.292} & \fst{.078} / \fst{.0229} / \fst{.043} \\
        \bottomrule
    \end{tabular*}
\end{table*}

\paragraph{Native-time supervision.}
Because query times are decoupled from input frames, queries are drawn at each source's full annotation rate and supervised at each label's exact measurement time.
Depth maps and LiDAR returns supervise same-time queries; 3D trajectories and static points that reproject consistently across frames supervise cross-time ones.
No label is warped to an input frame, which would assume a static world and smear moving objects, so LiDAR sweeps are used as recorded.
Supervision between the input frames forces the model to represent the scene continuously in time rather than map each image to its labels; in our ablation, continuous-time training improves tracking and depth even at the input frames (\cref{sec:ablations}).

\paragraph{Forecasting curriculum.}
Beyond the last observed frame, future tracks supervise how observed points move.
Future depth, which needs no correspondences, supervises what occupies a ray at a future time.
Both are drawn from a horizon withheld from the encoder, up to 2\,s ahead.
These queries enter only in the last 40\% of training, so the model first learns to reconstruct and track the observed scene before forecasting it (\cref{sec:supp_forecast_sup}).

\paragraph{Losses.}
Geometry is supervised in relative scale on every sample.
Predictions and ground truth are each divided by the mean distance of their observed points from their cameras~\cite{wang2024dust3r}, so points and camera translations share one scale, and compared with an $\ell_1$ loss in signed-log space~\cite{zhang2026d4rt}; rotations use a sign-invariant quaternion $\ell_1$ loss.
$\mathcal{L}_{\mathrm{query}}$ applies these losses to each decoded query's point, including forecasts, and its relative pose, and adds an $\ell_1$ loss on its image projection and binary cross entropy on its visibility and confidence.
$\mathcal{L}_{\mathrm{cam}}$ supervises the global camera head's per-frame poses.
On metric samples, $\mathcal{L}_{\mathrm{metric}}$ supervises $s$ through the metric geometry $s\,\hat g^{\mathrm{rel}}$ as the absolute value of the mean log ratio of predicted to ground-truth point distances, a pure scale fit that, unlike regressing the ground-truth normalizer, does not depend on which points are sampled.
The objective is
\begin{equation}
    \mathcal{L}=\mathcal{L}_{\mathrm{query}}+\mathcal{L}_{\mathrm{cam}}+\lambda_{\mathrm{metric}}\mathcal{L}_{\mathrm{metric}},
    \label{eq:training_objective}
\end{equation}
where $\lambda_{\mathrm{metric}}$ is kept small so that scale is absorbed mainly by $s$ rather than by distorting the geometry (\cref{sec:supp_losses}).

\paragraph{Implementation.}
The encoder and global camera head are initialized from VGGT-$\Omega$~\cite{wang2026vggtomega}, whose register-attention layers are loaded as full global attention, and are fine-tuned at $0.1\times$ the learning rate of the newly added modules.
We train for 100K steps with AdamW~\cite{loshchilov2019adamw} on 128 H100 GPUs, each processing one clip of 16--64 frames with 8192 point queries.
All training data come from 38 public synthetic and real datasets with rendered or sensor depth, multiview captures, and 3D trajectories, emphasizing dynamic scenes.
\Cref{sec:supp_training} lists all datasets and hyperparameters.

\section{Experiments}
\label{sec:experiments}
We evaluate one model across tasks and time regimes, comparing each setting with specialized state-of-the-art methods.
We test 3D tracking, video depth, and camera pose at the input frames (\cref{sec:at}), depth along any ray at any time and long-video 3D tracking between the input frames (\cref{sec:between}), and 3D track forecasting beyond the last frame (\cref{sec:forecasting}).
Finally, an ablation on matched data shows the gains of continuous-time over frame-indexed training, even at the input frames (\cref{sec:ablations}).

\begin{figure}[t]
    \centering
    \begin{minipage}[t]{0.49\columnwidth}
        \centering
        \footnotesize (a) Raw LiDAR: different times\par\smallskip
        \includegraphics[width=\linewidth]{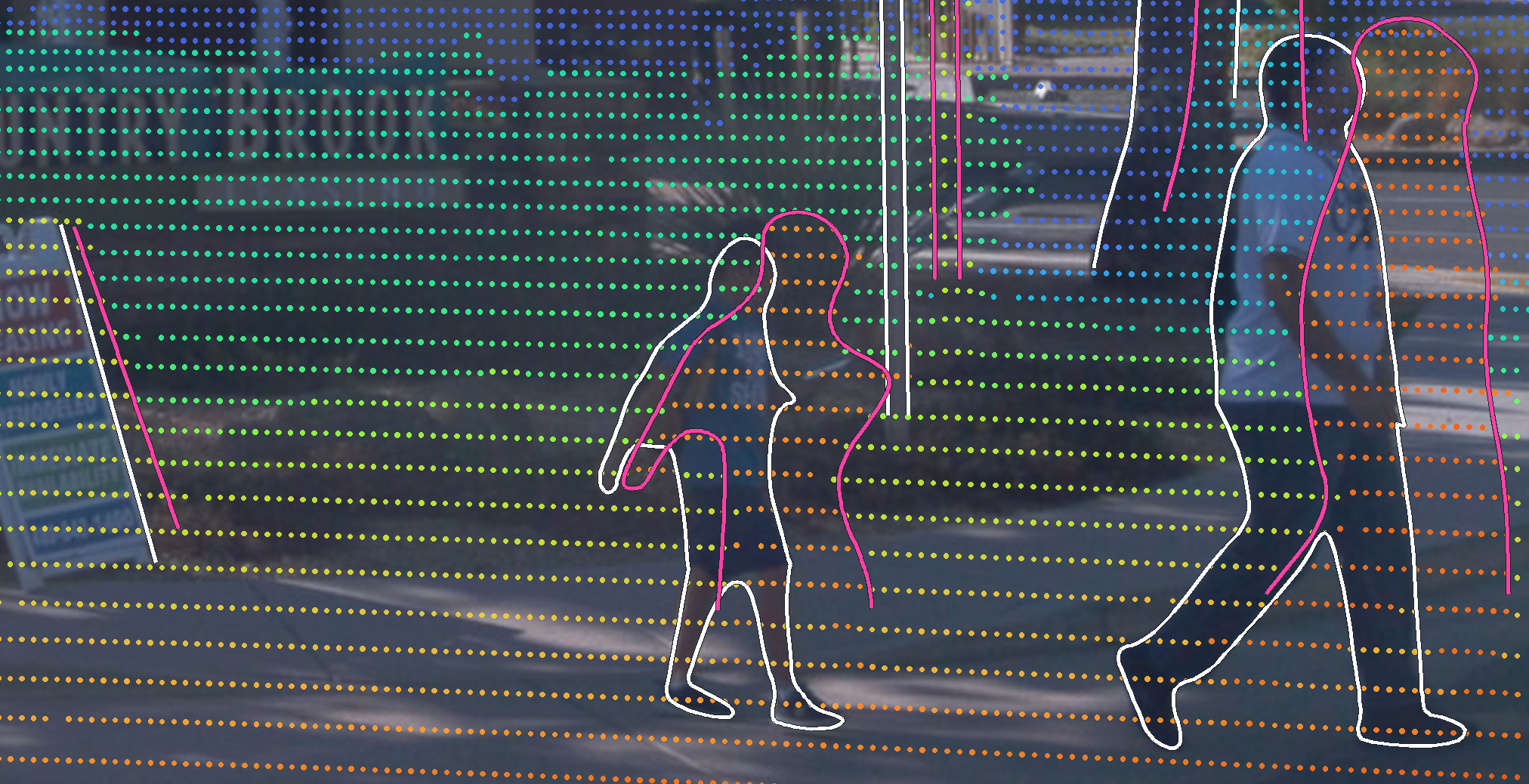}
    \end{minipage}\hfill
    \begin{minipage}[t]{0.49\columnwidth}
        \centering
        \footnotesize (b) \method: one RGB time\par\smallskip
        \includegraphics[width=\linewidth]{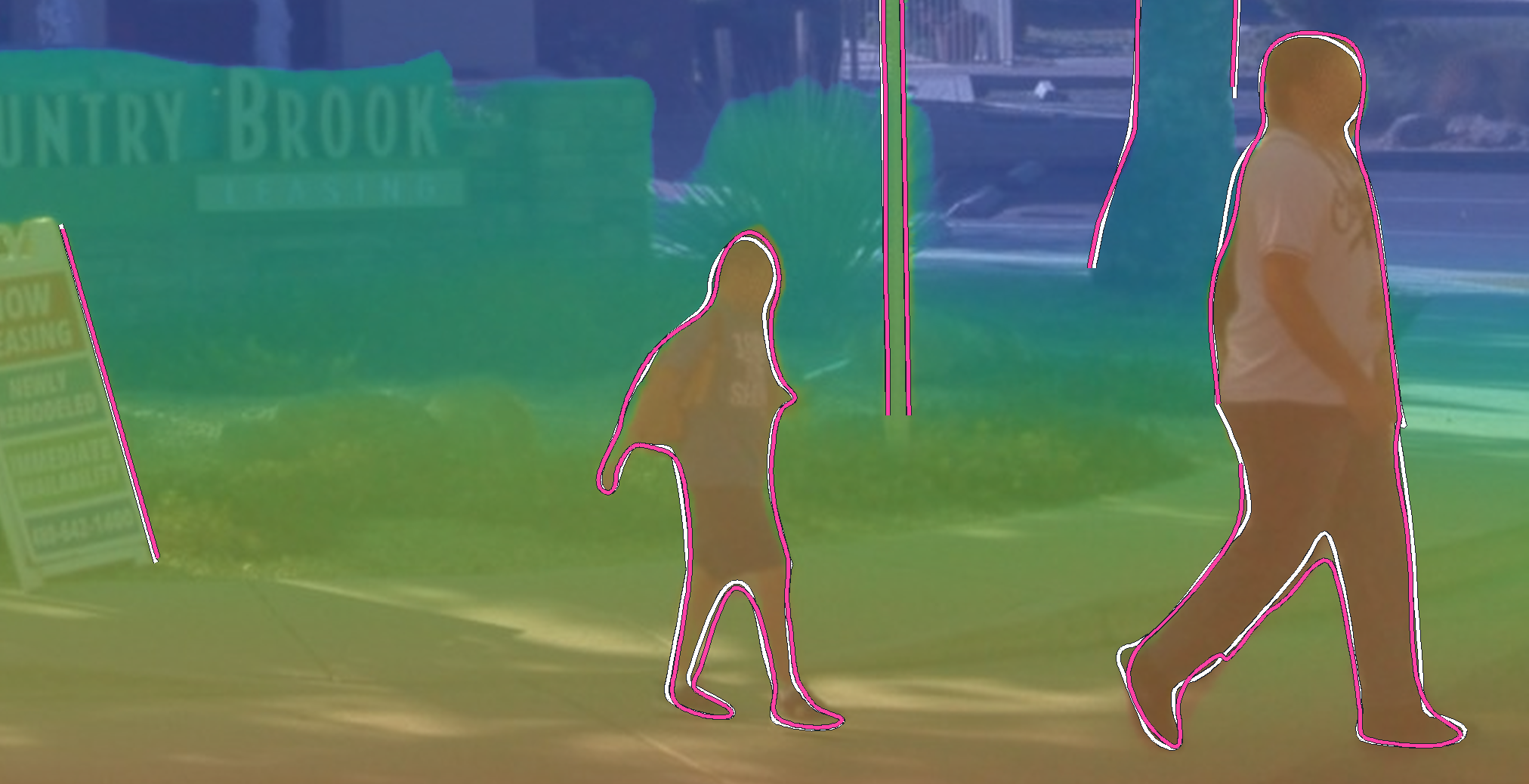}
    \end{minipage}
    \par\medskip
    \begin{tikzpicture}[trim axis left, trim axis right]
        \begin{axis}[
            scale only axis,
            width=0.80\columnwidth,
            height=0.27\columnwidth,
            xlabel={Offset to nearest input frame (ms)},
            ylabel={AbsRel $\downarrow$},
            xmin=0, xmax=100,
            xtick={12.5,37.5,62.5,87.5},
            xticklabels={0--25,25--50,50--75,75--100},
            xticklabel style={font=\scriptsize},
            ymin=0.13, ymax=0.28,
            ytick={0.15,0.20,0.25},
            yticklabel style={/pgf/number format/fixed, /pgf/number format/fixed zerofill, /pgf/number format/precision=2},
            ftplot,
            legend style={at={(0.5,1.02)}, anchor=south, draw=none,
                /tikz/every even column/.append style={column sep=5pt},
                legend image post style={xscale=0.6}, nodes={inner sep=1pt, font=\footnotesize}},
            legend columns=4,
        ]
            \node[anchor=north west, font=\footnotesize, inner sep=2pt] at (rel axis cs:0,1) {(c)};
            \addplot[ftbaseA] table[x=offset_ms,y=da3_frame,col sep=comma] {figures/data/lidar_time_all.csv};
            \addlegendentry{DA3}
            \addplot[ftbaseC, color=ftgray!75] table[x=offset_ms,y=omega_frame,col sep=comma] {figures/data/lidar_time_all.csv};
            \addlegendentry{VGGT-$\Omega$}
            \addplot[ftours] table[x=offset_ms,y=tempo4d,col sep=comma] {figures/data/lidar_time_all.csv};
            \addlegendentry{\method}
            \addplot[ftbaseA, dashed, mark options={solid}, forget plot] table[x=offset_ms,y=da3_ego,col sep=comma] {figures/data/lidar_time_all.csv};
            \addlegendimage{ftgray, dashed, line width=0.9pt}
            \addlegendentry{+ ego comp.}
            \addplot[ftbaseC, color=ftgray!75, dashed, mark options={solid}, forget plot] table[x=offset_ms,y=omega_ego,col sep=comma] {figures/data/lidar_time_all.csv};
        \end{axis}
    \end{tikzpicture}
    \caption{\textbf{Learn at native times, reconstruct at any time.}
    \mbox{(a) A} raw LiDAR sweep samples rays continuously, misaligning its depth edges~(\protect\tikz[baseline=-0.55ex]{\protect\draw[black, line width=2.0pt] (0,0)--(0.34,0); \protect\draw[color={rgb,255:red,255;green,65;blue,164}, line width=1.2pt] (0.014,0)--(0.326,0);}) with the RGB edges~(\protect\tikz[baseline=-0.55ex]{\protect\draw[black, line width=2.0pt] (0,0)--(0.34,0); \protect\draw[white, line width=1.2pt] (0.014,0)--(0.326,0);}).
    \mbox{(b) Trained} on such sweeps, \method generalizes to dense, aligned depth at one RGB time from video alone.
    \mbox{(c) On} Boreas~\cite{burnett2023boreas}, as returns lie farther in time from the input frames, \method's error stays flat, while frame-time baselines degrade, even with ego-motion compensation (dashed).}
    \label{fig:motion_compensation}
\end{figure}

\subsection{4D Reconstruction at Input Frames}
\label{sec:at}
\paragraph{3D tracking.}
\label{sec:tracking_results}
\Cref{tab:tracking} evaluates 3D tracking, decoded across time from each benchmark query point to every frame of the full-length videos in the Aria Digital Twin (ADT), DriveTrack, and Panoptic Studio subsets of TAPVid-3D~\cite{koppula2024tapvid3d} (\cref{sec:supp_tapvid3d}).
We compare with trackers~\cite{karaev2025cotracker3,jain2026trackeverything} given estimated depth~\cite{wang2026vggtomega,lin2025da3} and with methods that estimate geometry and motion jointly~\cite{xiao2025spatialtrackerv2,luo2026fourrc,jeon2026point4d}.
We exclude Any4D~\cite{karhade2025any4d}, V-DPM~\cite{sucar2026vdpm}, and TrackCraft3R~\cite{nam2026trackcraft3r}, which track from one reference frame and thus need a windowed pass per query frame, too costly for full-length videos; D4RT~\cite{zhang2026d4rt} releases no code and, as noted in~\cite{jain2026trackeverything}, reports only the first 48 frames of each video, so its published numbers are shown only for reference.
\method achieves the best 3D-AJ and APD$_{\mathrm{3D}}$ on every subset, raising mean 3D-AJ from 14.4 to 26.3 over the strongest baseline, CoTracker3~\cite{karaev2025cotracker3} with VGGT-$\Omega$~\cite{wang2026vggtomega}.
Its occlusion accuracy, an image-space score, remains competitive with the best method on each subset.
Lifting 2D tracks with separately estimated depth compounds the errors of both, whereas \method estimates each point's depth and motion together from one representation shared across time.
In \cref{fig:recon_comparison}, where little parallax or intermittent occlusion leaves per-frame depth ambiguous, the baselines lose the object, while \method resolves the ambiguity from the object's motion over time.
In metric scale, which the joint methods do not predict, the trackers given Depth Anything 3~\cite{lin2025da3} depth reach at most 4.6 mean 3D-AJ, against 20.8 for \method.

\begin{table}[t]
    \centering
    \caption{\textbf{Long-video tracking on PointOdyssey~\cite{zheng2023point}.} All 13 test sequences (1,149--4,325 frames), RGB input, moving points only, scored on every annotated frame with the TAPVid-3D~\cite{koppula2024tapvid3d} metrics of \cref{tab:tracking}, after one global scale per sequence. FPS: end-to-end throughput over the test set, with all methods on the same GPU.}
    \label{tab:long_horizon_tracking}
    \scriptsize
    \setlength{\tabcolsep}{2pt}
    \begin{tabular*}{\columnwidth}{@{\extracolsep{\fill}}lcccc@{}}
        \toprule
        Method & 3D-AJ $\uparrow$ & APD$_{\mathrm{3D}}$ $\uparrow$ & OA $\uparrow$ & FPS $\uparrow$ \\
        \midrule
        CoTracker3~\cite{karaev2025cotracker3} + VGGT-$\Omega$~\cite{wang2026vggtomega} & \snd{5.1} & \snd{9.6} & 62.0 & \snd{7.9} \\
        Point4D~\cite{jeon2026point4d} & 1.0 & 2.4 & 60.4 & 7.5 \\
        TrackEverything~\cite{jain2026trackeverything} + VGGT-$\Omega$~\cite{wang2026vggtomega} & 2.9 & 6.1 & \snd{63.2} & 2.2 \\
        \midrule
        \textbf{\method} & \fst{5.8} & \fst{12.0} & \fst{73.4} & \fst{13.3} \\
        \bottomrule
    \end{tabular*}
\end{table}

\begin{figure*}[t]
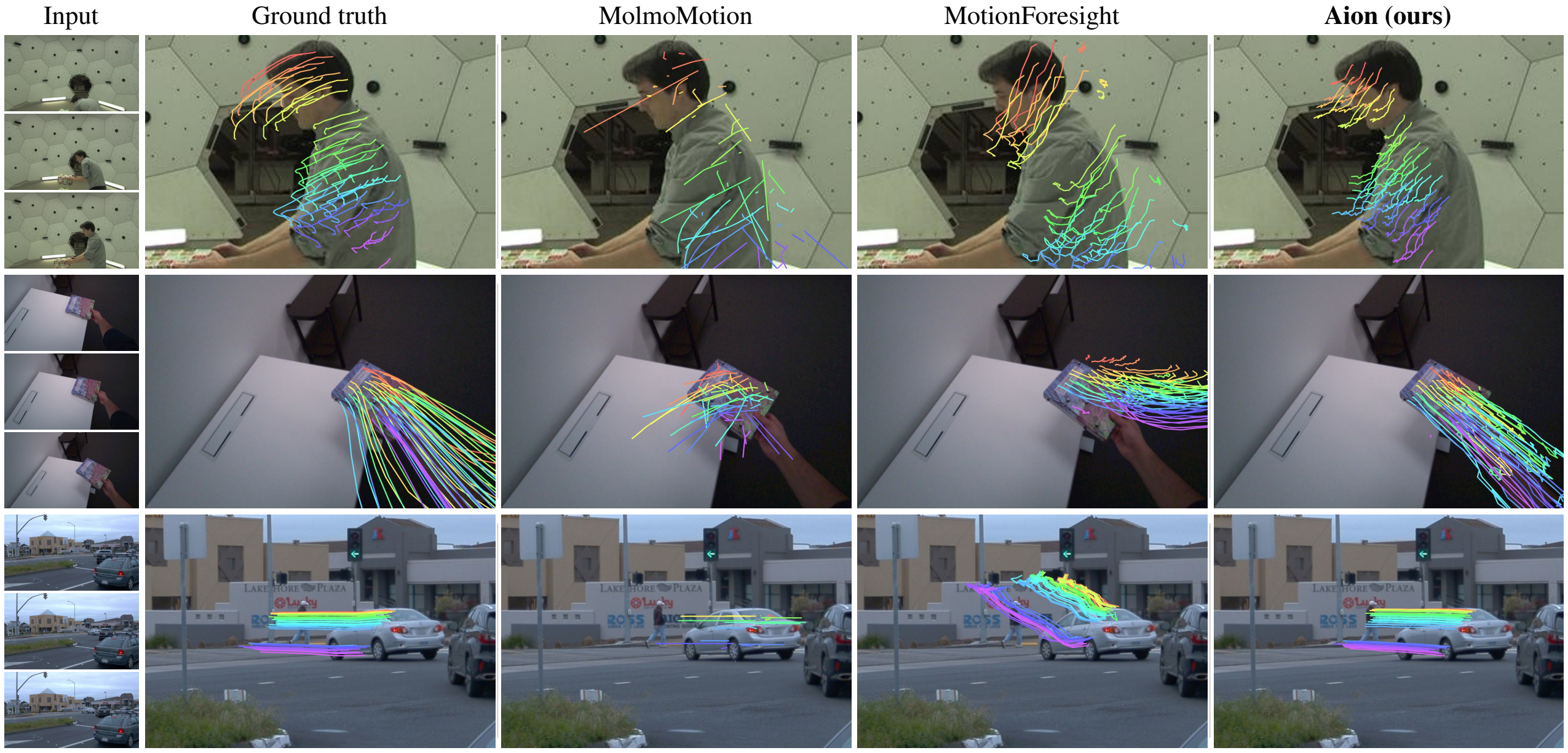

    \centering
    \begin{tikzpicture}[x=1cm,y=1cm,font=\footnotesize]
        \def\fcL{0}      %
        \def\fcI{1.4456} %
        \def\fcW{3.761}  %
        \def\fcH{2.5073} %
        \def\fcG{0.07}   %
        \def\fcT{0.8131} %
        \tikzset{hdr/.style={anchor=base,text height=1.7ex,text depth=0.4ex,inner sep=0}}
        \node[hdr] at ({\fcL+0.5*\fcI},0.12) {Input};
        \foreach \c/\name in {0/{Ground truth},1/{MolmoMotion},2/{MotionForesight},3/{\textbf{\method (ours)}}}{
            \node[hdr] at ({\fcL+\fcI+\fcG+\c*(\fcW+\fcG)+0.5*\fcW},0.12) {\name};}
        \foreach \r/\row in {0/pstudio, 1/adt, 2/drive}{   %
            \pgfmathsetmacro{\fcY}{-\r*(\fcH+\fcG)}
            \foreach \k in {0,1,2}{
                \node[anchor=north west,inner sep=0] at ({\fcL},{\fcY-\k*(\fcT+0.034)})
                    {\includegraphics[width=\fcI cm,height=\fcT cm]{figures/forecast2d/\row_in\k.jpg}};}
            \foreach \c/\m in {0/gt,1/molmo,2/mf,3/ours}{
                \node[anchor=north west,inner sep=0] at ({\fcL+\fcI+\fcG+\c*(\fcW+\fcG)},\fcY)
                    {\includegraphics[width=\fcW cm,height=\fcH cm]{figures/forecast2d/\row_\m.jpg}};}
            \draw[gray!45,line width=0.3pt] ({\fcL+\fcI+0.5*\fcG+1*(\fcW+\fcG)},{\fcY-0.1}) -- ++(0,{-\fcH+0.2});   %
            \draw[gray!45,line width=0.3pt] ({\fcL+\fcI+0.5*\fcG+3*(\fcW+\fcG)},{\fcY-0.1}) -- ++(0,{-\fcH+0.2});   %
        }
    \end{tikzpicture}
    \caption{\textbf{Comparison of 3D track forecasts.}
    Rows show input frames (left) and, on the last observed frame, the next 1.5\,s of motion: ground-truth tracks and each method's 3D forecasts, with each query point in the same color across panels.
    \method's forecasts stay close to the ground-truth motion of the moving person (top), the handheld book (middle), and the crossing car (bottom), whereas MolmoMotion's~\cite{zhang2026molmomotion} forecasts fall short or scatter and MotionForesight's~\cite{bharadhwaj2026motionforesight} veer off course.}
    \label{fig:forecast_qual}
\end{figure*}

\paragraph{Video depth.}
\label{sec:standard_geometry}
Following~\cite{wang2025pi3}, \cref{tab:geometry} evaluates depth, decoded at every pixel at each frame's time, on four dynamic benchmarks to focus on changing geometry: Sintel~\cite{butler2012sintel}, Bonn~\cite{palazzolo2019refusion}, TUM-dynamics~\cite{sturm2012tum}, and the ParallelDomain-4D (PD4D)~\cite{vanhoorick2024gcd} test set, whose driving scenes add fast-moving cameras and vehicles.
Baselines are 3D~\cite{wang2025pi3,lin2025da3,wang2026vggtomega} and 4D~\cite{xiao2025spatialtrackerv2,karhade2025any4d,sucar2026vdpm,luo2026fourrc,jeon2026point4d} reconstruction methods; D4RT is omitted, as we could not reproduce its protocol or reported numbers for shared baselines.
Up to scale, \method is best on Sintel, Bonn, and PD4D and second on TUM-dynamics, and cuts the AbsRel of VGGT-$\Omega$ by 24--72\%.
In metric scale, its AbsRel is 33--72\% below that of the next best method, Depth Anything~3.

\paragraph{Camera pose.}
The camera head's trajectories, predicted in the same forward pass as depth, are scored on the same benchmarks and baselines (\cref{tab:geometry}).
\method has the lowest ATE on every benchmark, 57\% below VGGT-$\Omega$'s on Sintel and 27\% below on TUM-dynamics, and the lowest relative translation and rotation errors on Sintel, Bonn, and TUM-dynamics.
In metric scale, its error is lowest everywhere, with ten times lower ATE than Depth Anything~3 on PD4D.

\subsection{4D Reconstruction Between Input Frames}
\label{sec:between}
\begin{table}[t]
    \centering
    \caption{\textbf{3D track forecasting on TAPVid-3D-Future.} Average (ADE) and final (FDE) displacement error in cm over 1.5\,s in the last observed camera, without alignment. Static holds Depth Anything 3~\cite{lin2025da3} positions, and constant velocity extends TrackCraft3R~\cite{nam2026trackcraft3r} tracks from the history.}
    \label{tab:forecasting}
    \scriptsize
    \setlength{\tabcolsep}{1.4pt}
    \begin{tabular*}{\columnwidth}{@{\extracolsep{\fill}}l*{6}{c}@{}}
        \toprule
        & \multicolumn{2}{c}{ADT} & \multicolumn{2}{c}{DriveTrack} & \multicolumn{2}{c}{Panoptic Studio} \\
        \cmidrule(lr){2-3}\cmidrule(lr){4-5}\cmidrule(lr){6-7}
        Method & ADE & FDE & ADE & FDE & ADE & FDE \\
        \midrule
        Static & \snd{34.4} & \snd{49.3} & 552.4 & 815.2 & 82.7 & 86.8 \\
        Const.\ velocity & 38.7 & 60.9 & 458.4 & \snd{610.9} & 86.5 & 99.0 \\
        Video gen.\,+\,track. & 38.9 & 51.2 & \snd{416.9} & 614.1 & \snd{78.9} & 84.8 \\
        MolmoMotion~\cite{zhang2026molmomotion} & \snd{34.4} & 51.9 & 552.2 & 814.5 & 86.9 & 93.9 \\
        MotionForesight~\cite{bharadhwaj2026motionforesight} & 37.8 & 49.9 & 501.6 & 727.2 & 80.2 & \snd{84.0} \\
        \midrule
        \textbf{\method} & \fst{26.9} & \fst{46.1} & \fst{341.2} & \fst{395.7} & \fst{34.5} & \fst{45.6} \\
        \bottomrule
    \end{tabular*}
\end{table}

\paragraph{Depth along any ray at any time.}
\label{sec:motion_compensation}
Reconstructing depth along arbitrary rays and times requires modeling continuous camera and object motion.
Raw LiDAR sweeps capture exactly this motion, as each return measures depth along one ray at its own instant while the sensor and scene move, in a pattern unobservable from the RGB input (\cref{fig:motion_compensation}a).
\method is trained on such sweeps as recorded and evaluated on the Boreas test set~\cite{burnett2023boreas} (\cref{sec:supp_lidar}).
Given only the video, we query it at each return's ray and time, aligning scale per clip and isolating the effect of the time offset.
Its error stays nearly constant across offsets of up to 100\,ms from the nearest input frame and is the lowest even near the frames~(\cref{fig:motion_compensation}c).
Depth Anything 3~\cite{lin2025da3} and VGGT-$\Omega$~\cite{wang2026vggtomega} predict depth only at frame times, so their error grows with the offset, by up to 15\%; ego-motion compensation with predicted poses helps only partly, as it propagates pose error and cannot account for object motion.
In metric scale, \method's AbsRel is 39\% lower than that of Depth Anything 3, even with compensation (0.204 vs.\ 0.333).
Though supervised in real-world driving only by sparse LiDAR, \method generalizes to dense depth at one RGB instant, aligned with the image for static structures and moving people (\cref{fig:motion_compensation}b).

\paragraph{Long-video tracking.}
\label{sec:long_horizon}
Decoding between the input frames also lets \method track videos with far more frames than it can encode or has seen in training.
We track moving points from the first frame through every frame of the full-length PointOdyssey test sequences~\cite{zheng2023point}, which have 1,149 to 4,325 frames against at most 64 in training (\cref{sec:supp_po_long}).
Since consecutive frames overlap heavily at video rates, \method covers each sequence by encoding a sparse subset, about one frame in nine within a budget of 256 frames, four times the training maximum.
The frames in between are decoded from this global, continuous-time representation, without windows or stitching.
CoTracker3~\cite{karaev2025cotracker3}, Point4D~\cite{jeon2026point4d}, and TrackEverything~\cite{jain2026trackeverything} instead must process every frame to track through it, using their released long-video inference online or in overlapping windows; TrackEverything also compresses past frames into a persistent scene memory.
While \method's memory is bounded by its encoder budget, all methods run on one 94\,GB H100 NVL so that memory-heavy baselines such as TrackEverything can complete; SpatialTrackerV2~\cite{xiao2025spatialtrackerv2}, 4RC~\cite{luo2026fourrc}, V-DPM~\cite{sucar2026vdpm}, and Any4D~\cite{karhade2025any4d} have no long-video mode and still run out of memory on videos of this length.
Absolute scores are low for all methods, as each moving point must be tracked through thousands of frames.
\method is the most accurate on every metric and the fastest of all methods (\cref{tab:long_horizon_tracking}).
Over CoTracker3 + VGGT-$\Omega$, the strongest baseline, it improves 3D-AJ by 0.7, APD$_{\mathrm{3D}}$ by 2.4, and OA by 11.4 points, and runs 1.7$\times$ faster.

\subsection{4D Forecasting Beyond the Last Frame}
\label{sec:forecasting}
Queried beyond the last frame, the same representation also forecasts how observed points move.
We follow the protocol of MotionForesight~\cite{bharadhwaj2026motionforesight} but score forecasts against ground-truth 3D tracks rather than tracker pseudo-labels, deriving TAPVid-3D-Future from the TAPVid-3D minival split by taking 3\,s clips and splitting each into 1.5\,s of RGB history and a 1.5\,s future whose frames, tracks, and camera poses are withheld.
Methods predict the 3D positions of query points from the history every 0.1\,s into the future, in the last observed camera, which separates scene motion from future camera motion, and are scored by metric ADE and FDE.
Baselines are two extrapolations on Depth Anything~3 geometry, which hold points static or continue their TrackCraft3R~\cite{nam2026trackcraft3r} tracks at constant velocity; video generation~\cite{jiang2025vace,wan2025wan} followed by the same tracking over the history and generated frames; and the dedicated forecasters MolmoMotion~\cite{zhang2026molmomotion} (without language conditioning, as in~\cite{bharadhwaj2026motionforesight}) and MotionForesight.
\method has the lowest ADE and FDE on every subset (\cref{tab:forecasting}), on average 32\% and 29\% below the strongest baseline per subset.
On ADT, holding points static is the strongest baseline.
On DriveTrack and Panoptic Studio, \method's FDE is 46\% below that of MotionForesight, the stronger of the two dedicated forecasters.
\method anticipates turns and changes in speed that the baselines miss, in benchmark and in-the-wild videos alike (\cref{fig:forecast_qual,fig:qualitative}).
Beyond 3D tracks, it also forecasts future depth and camera pose (\cref{sec:supp_future_pose_depth}).

\begin{table}[t]
    \centering
    \caption{\textbf{From frame-indexed to continuous-time training.} The indexed baseline trains without LiDAR, with frame indices but no timestamps; adding LiDAR snaps each return to its nearest frame, while continuous time uses the physical timestamps of frames and returns. Tracking averages 48-frame clips from the TAPVid-3D~\cite{koppula2024tapvid3d} subsets, and depth averages the benchmarks of \cref{tab:geometry}.}
    \label{tab:continuous_ablation}
    \scriptsize
    \setlength{\tabcolsep}{2.0pt}
    \begin{tabular*}{\columnwidth}{@{\extracolsep{\fill}}lcccc@{}}
        \toprule
        & \multicolumn{2}{c}{Tracking (3D-AJ $\uparrow$)}
        & \multicolumn{2}{c}{Depth (AbsRel $\downarrow$)} \\
        \cmidrule(lr){2-3}\cmidrule(lr){4-5}
        Cumulative recipe & Aligned & Metric & Aligned & Metric \\
        \midrule
        Indexed baseline & 5.6 & 4.5 & \snd{.159} & \snd{.167} \\
        \quad + LiDAR data & \snd{6.4} & \snd{5.4} & .176 & .185 \\
        \midrule
        \quad + continuous time & \fst{20.0} & \fst{15.1} & \fst{.077} & \fst{.079} \\
        \bottomrule
    \end{tabular*}
\end{table}

\subsection{Ablations}
\label{sec:ablations}
\Cref{tab:continuous_ablation} builds up our recipe from a frame-indexed baseline, as in prior 3D and 4D GFMs~\cite{wang2026vggtomega,wang2025pi3,zhang2026d4rt,xiao2025spatialtrackerv2,jeon2026point4d}, where frames carry indices but no timestamps and are queried and supervised only at those frames.
All rows share a reduced but matched training recipe and are evaluated at the input frames with the metrics of \cref{tab:tracking,tab:geometry}; scores are thus lower than the main model's, but differences between rows remain meaningful.
Adding LiDAR to the frame-indexed model forces each return onto its nearest input frame, misplacing returns on moving objects and on static structure seen from a moving sensor.
Tracking improves slightly, as the LiDAR data also supplies tracks for driving scenes, but the misplaced returns act as label noise, worsening depth on every benchmark and raising aligned AbsRel from 0.159 to 0.176.
Both indexed variants track poorly, as indices carry no information about when frames were captured, leaving cross-time correspondence hard to learn in this reduced setting.
Our continuous-time formulation instead uses physical timestamps for inputs and queries and supervises each LiDAR return directly at its own time, including between the input frames.
This gives the best tracking and depth, raising aligned \mbox{3D-AJ} from 6.4 to 20.0 and cutting aligned AbsRel from 0.176 to 0.077, with similar metric gains (\mbox{3D-AJ} 5.4 to 15.1, AbsRel 0.185 to 0.079).

A separate ablation shows that relative spatial and temporal encodings together improve tracking and geometry~(\cref{sec:supp_rope_ablation}).

\FloatBarrier
\section{Conclusion}
\label{sec:conclusion}

We present \method, a geometry foundation model that represents a dynamic scene in continuous time rather than at its input frames.
Encoded once from timestamped frames, this global representation locates any observed point at any time, including the future, by implicitly modeling camera and object motion, and learns from every label at the time it was measured.
Trained only on public data, one model reconstructs, tracks, and forecasts at, between, and beyond the input frames, outperforming the specialists of each setting.

\paragraph{Limitations and future work.}
Native-time supervision relies on accurate timestamps and calibration.
Within a bounded encoder budget, very long videos are sampled more sparsely, making fast motion between the sampled frames harder to recover.
\method's estimates and forecasts are deterministic and, under ambiguity such as an unobserved intention, regress toward an average; generative or goal-conditioned models could better capture the range of plausible motion instead of a single guess.
More broadly, \method's metric 4D representation, which extends into the future, could also serve as a geometry and motion prior for learning robot policies.

\FloatBarrier
\newif\ifmergedrefs\mergedrefstrue
\newif\ifsuppcites
\ifsupprefsonly\suppcitestrue\else\ifmergedrefs\suppcitestrue\else\suppcitesfalse\fi\fi
\ifsupprefsonly\else
{
    \small
    \bibliographystyle{ieeenat_fullname}
    \bibliography{main}
}
\fi
\ifsupprefsonly\let\cite\aionorigcite\fi %
\clearpage
\ifcsname ifmergedrefs\endcsname\else
\setcounter{page}{1}
\fi
\maketitlesupplementary
\ifcsname ifmergedrefs\endcsname\else
\setcounter{figure}{0}\setcounter{table}{0}
\renewcommand{\theHfigure}{supp.\arabic{figure}}\renewcommand{\theHtable}{supp.\arabic{table}}%
\fi
\appendix %
\ifcsname ifsuppcites\endcsname\else\expandafter\newif\csname ifsuppcites\endcsname\suppcitesfalse\fi %
\ifsuppcites\else\renewcommand{\cite}[2][]{\unskip}\fi
\crefalias{section}{suppsec}\crefalias{subsection}{suppsec}\crefalias{subsubsection}{suppsec}\crefalias{paragraph}{suppsec}
\crefalias{figure}{suppfig}\crefalias{table}{supptab}
\crefalias{appendix}{suppsec}\crefalias{subappendix}{suppsec}\crefalias{subsubappendix}{suppsec}

\section{Implementation Details}
\label{sec:supp_impl}
We detail the architecture of \method, its losses and forecasting supervision, and its training data and recipe.
\begin{table*}[t]
    \centering
    \caption{\textbf{Training data.} All 38 datasets are public. Tracks are 3D point trajectories, SfM tracks are static points matched across views by structure from motion, and LiDAR supervises depth along each return's ray at its own time. Metric marks metric-scale labels. Sources with motion also supervise forecasting with the same labels (\cref{sec:supp_forecast_sup}).}
    \label{tab:training_data}
    \scriptsize
    \setlength{\tabcolsep}{4pt}
    \begin{tabular*}{\textwidth}{@{\extracolsep{\fill}}lllc@{\hspace{16pt}}c@{\hspace{16pt}}lllc@{}}
        \toprule
        Dataset & Type & Supervision & Metric && Dataset & Type & Supervision & Metric \\
        \cmidrule{1-4}\cmidrule{6-9}
        PointOdyssey~\cite{zheng2023point} & Synthetic & Pose, tracks & \checkmark && Mid-Air~\cite{fonder2019midair} & Synthetic & Pose, depth & \checkmark \\
        Kubric MOVi-F~\cite{greff2022kubric} & Synthetic & Pose, tracks & \checkmark && Hypersim~\cite{roberts2021hypersim} & Synthetic & Pose, depth & \checkmark \\
        CoTracker3 Kubric~\cite{karaev2025cotracker3} & Synthetic & Pose, tracks & \checkmark && UnrealStereo4K~\cite{tosi2021smdnets} & Synthetic & Pose, depth & \checkmark \\
        HOT3D~\cite{banerjee2025hot3d} & Real & Pose, tracks & \checkmark && OmniWorld-Game~\cite{zhou2026omniworld} & Synthetic & Pose, depth & \checkmark \\
        Stereo4D~\cite{jin2025stereo4d} & Real & Pose, tracks & \checkmark && TartanAir V2~\cite{wang2020tartanair} & Synthetic & Pose, depth & \checkmark \\
        HOI4D~\cite{liu2022hoi4d} & Real & Tracks & \checkmark && TartanGround~\cite{patel2025tartanground} & Synthetic & Pose, depth & \checkmark \\
        Dynamic Replica~\cite{karaev2023dynamicstereo} & Synthetic & Pose, depth, tracks & \checkmark && MVS-Synth~\cite{huang2018deepmvs} & Synthetic & Pose, depth & \checkmark \\
        Syn4D~\cite{jiang2026syn4d} & Synthetic & Pose, depth, tracks & \checkmark && WildRGB-D~\cite{xia2024wildrgbd} & Real & Pose, depth & \checkmark \\
        SynthVerse~\cite{zhao2026synthverse} & Synthetic & Pose, depth, tracks & \checkmark && ScanNet~\cite{dai2017scannet} & Real & Pose, depth & \checkmark \\
        BEDLAM~\cite{black2023bedlam} & Synthetic & Pose, depth, tracks & \checkmark && ScanNet++~\cite{yeshwanth2023scannetpp} & Real & Pose, depth & \checkmark \\
        BEDLAM2.0~\cite{tesch2025bedlam2} & Synthetic & Pose, depth, tracks & \checkmark && Mapillary Metropolis~\cite{mapillary2021metropolis} & Real & Pose, depth & \checkmark \\
        ParallelDomain-4D~\cite{vanhoorick2024gcd} & Synthetic & Pose, depth, tracks & \checkmark && Boreas~\cite{burnett2023boreas} & Real & Pose, LiDAR & \checkmark \\
        SAIL-VOS 3D~\cite{hu2021sailvos3d} & Synthetic & Pose, depth, tracks & \checkmark && Waymo Open~\cite{sun2020waymo} & Real & Pose, LiDAR, tracks & \checkmark \\
        Virtual KITTI 2~\cite{cabon2020vkitti2} & Synthetic & Pose, depth, flow & \checkmark && NVIDIA PhysicalAI-AV~\cite{nvidia2025physicalaiav} & Real & Pose, LiDAR, tracks & \checkmark \\
        Spring~\cite{mehl2023spring} & Synthetic & Pose, depth, flow & \checkmark && ZOD~\cite{alibeigi2023zod} & Real & Pose, LiDAR & \checkmark \\
        BEHAVIOR-1K~\cite{li2022behavior1k} & Synthetic & Pose, depth, flow & \checkmark && Map-free~\cite{arnold2022mapfree} & Real & Pose, SfM tracks & \checkmark \\
        Aria Digital Twin~\cite{pan2023adt} & Real & Pose, depth & \checkmark && DL3DV~\cite{ling2024dl3dv} & Real & Pose, SfM tracks & \\
        Aria Synthetic Env.~\cite{avetisyan2024scenescript} & Synthetic & Pose, depth & \checkmark && MVImgNet~\cite{yu2023mvimgnet} & Real & Pose, SfM tracks & \\
        EDEN~\cite{le2021eden} & Synthetic & Pose, depth & \checkmark && BlendedMVG~\cite{yao2020blendedmvs} & Synthetic & Pose, depth & \\
        \bottomrule
    \end{tabular*}
\end{table*}

\subsection{Query Decoder}
\label{sec:supp_arch}
The query decoder has eight cross-attention blocks of width 1024, with 16 attention heads and a feed-forward expansion ratio of four, and reads only the scene representation, the concatenated outputs of the encoder's final frame-attention and global-attention layers.
Each query's local appearance is a $9\times9$ RGB patch around $(u,v)$, as in D4RT~\cite{zhang2026d4rt}, replaced by a learned null embedding when no input frame exists at $t_{\mathrm{src}}$.
The confidence head reads the detached query token and predicts whether the query's scale-free signed-log XYZ error is below 0.01.

\subsection{Spacetime Encoding}
\label{sec:supp_spacetime}
In the encoder's global attention and in the decoder, temporal RoPE~\cite{su2024roformer} rotates a quarter of each attention head's channels by time, with periods spanning 0.2 to 120\,s, and leaves the rest unrotated, so they attend as in the pretrained encoder.
In the decoder, half of the heads rotate by source time and half by target time.
On the source-time heads, a further quarter of the channels is rotated by image position, using patch centers for keys and source pixels for queries.
The target-time heads have no spatial rotation, since the point's pixel at the target time is unknown.
Timestamp embeddings and query-time encodings are sinusoids with periods spanning 0.03 to 120\,s, and query pixels use Fourier features.
The final projection of the timestamp embedding is zero-initialized, leaving the pretrained encoder unchanged at initialization.
The relative encodings are ablated in \cref{sec:supp_rope_ablation}.

\subsection{Relative-Pose Head}
\label{sec:supp_pose}
The relative-pose head reads the decoded query token and predicts the camera motion from $t_{\mathrm{src}}$ to $t_{\mathrm{tgt}}$, $G_{t_{\mathrm{src}}}^{-1}G_{t_{\mathrm{tgt}}}$, where $G_t$ maps camera coordinates at time $t$ into the shared $t=0$ reference, as a quaternion rotation and a translation in the shared relative scale.
Unlike the global camera head, which reads the encoder's per-frame camera tokens, it is conditioned on the query times and can therefore predict camera motion to any time, including the future.
Targets at times between recorded poses are interpolated in SE(3).
The target depends only on the time pair, so the loss averages queries within each time pair before averaging across pairs.
With $t_{\mathrm{src}}=0$ and a future $t_{\mathrm{tgt}}$, the relative pose is the future camera pose in the last observed camera.
At inference, poses at observed times come from the global camera head, and a future pose is read out by averaging the relative-pose predictions of a grid of queries across the last observed frame, with quaternions sign-aligned and renormalized (\cref{sec:supp_future_pose_depth}).

\subsection{Loss Details}
\label{sec:supp_losses}
With $\psi(x)=\operatorname{sgn}(x)\log(1+|x|)$ applied elementwise, $\mathcal{L}_{\mathrm{query}}$ and $\mathcal{L}_{\mathrm{cam}}$ compare points and camera translations $g$ as
\begin{equation*}
    \big\|\psi\big(\hat g^{\mathrm{rel}}/\hat a\big)-\psi\big(g^\star/a^\star\big)\big\|_1,
\end{equation*}
where $\hat a$ and $a^\star$ are the mean distances of the observed predicted and ground-truth points from their cameras.
Within $\mathcal{L}_{\mathrm{query}}$, points have weight 1; image projections, visibility, and relative poses 0.1; and confidence 0.05.
Poses in $\mathcal{L}_{\mathrm{cam}}$ have weight 1, and $\lambda_{\mathrm{metric}}=0.05$.
The metric loss is $\mathcal{L}_{\mathrm{metric}}=\big|\operatorname{mean}_i\log\big(s\,\|\hat g^{\mathrm{rel}}_i\|/\|g^\star_i\|\big)\big|$ over the observed points of metric samples.
Its gradient also reaches $\hat g^{\mathrm{rel}}$, so the relative geometry and the scale $s$ are fitted jointly; otherwise the scale of the relative geometry would be unconstrained, with $s$ compensating for any change.
The low weight keeps the metric term from distorting the geometry.

\subsection{Forecasting Supervision}
\label{sec:supp_forecast_sup}
Future targets are sampled within the withheld tail, which avoids biasing training toward short horizons.
Future tracks and depth are supervised only on sources with motion, since the geometry of a static scene stays unchanged in the future.
Both are expressed in the last observed camera, with future depth z-buffered onto its pixels.
A future track's anchor, the point's position at $t=0$, is decoded without gradients, so the future displacement head learns only the point's motion beyond it.
Forecast queries enter at step 60K, when the future displacement head is added with its own learning rate of $10^{-4}$ and warm-up; before then, forecasting sources are sampled without future tails.

\subsection{Training Data and Recipe}
\label{sec:supp_training}
\Cref{tab:training_data} lists the 38 public training datasets.
We use AdamW~\cite{loshchilov2019adamw} with $\beta_1=0.9$, $\beta_2=0.95$, and weight decay $0.05$.
The pretrained tokenizer and backbone train at a learning rate of $10^{-5}$ and new modules at $10^{-4}$, with 10K warm-up steps over 100K steps.
Each clip has 16, 24, 32, 48, or 64 frames, subject to the sequence length, sampled at a random stride, and frames are randomly cropped to an aspect ratio drawn per clip from 3:4, 1:1, 4:3, 3:2, 16:9, 2:1, and 10:3.
Appearance augmentation applies temporally consistent color jitter and occasional Gaussian blur.
Query sampling favors depth boundaries and moving tracks.
Training uses bfloat16 mixed precision, per-module gradient-norm clipping at 1, and an exponential moving average with decay $0.9998$, whose weights we report.
For datasets without 3D tracks, we derive them where other annotations allow, such as meshes, object poses, or depth and LiDAR with tracked 3D boxes or segmentations.

\section{Evaluation Protocols}
\label{sec:supp_protocols}
We detail the protocol of each benchmark in the main paper and how each baseline is run.
Baselines use their released checkpoints, and all VGGT-$\Omega$~\cite{wang2026vggtomega} results use the 1B/416 reproduction checkpoint that its authors recommend for benchmark comparisons.

\subsection{TAPVid-3D}
\label{sec:supp_tapvid3d}
We use the official TAPVid-3D evaluation code~\cite{koppula2024tapvid3d} and evaluate every video in full.
Timestamps follow each subset's frame rate, 10\,Hz for DriveTrack~\cite{balasingam2024drivetrack} and 30\,Hz for ADT~\cite{pan2023adt} and Panoptic Studio~\cite{joo2015panoptic}, as TAPVid-3D does not provide them.
\method encodes each video once and decodes every pair of query point and target frame.
Aligned rows use the benchmark's global median scale alignment, and metric rows score the same predictions without a scale fit.
A point is predicted visible when its visibility logit is positive.
Baselines receive RGB only and, since TAPVid-3D queries start at any frame, track each query forward and backward from its source frame.
CoTracker3~\cite{karaev2025cotracker3} tracks offline in both directions, and its tracks are lifted with Depth Anything 3~\cite{lin2025da3} or VGGT-$\Omega$ depth and intrinsics estimated in windows with chained scales.
TrackEverything~\cite{jain2026trackeverything} also runs on the time-reversed video, as in its bidirectional evaluation.
SpatialTrackerV2~\cite{xiao2025spatialtrackerv2} uses its released bidirectional offline tracker, with each query anchored at its predicted depth rather than ground truth.
Point4D's~\cite{jeon2026point4d} released long-video inference tracks from the first frame only, so each query starts in the chunk holding its source frame and is handed forward and backward with its own Sim(3) chaining.
4RC~\cite{luo2026fourrc} decodes each query from its source frame in overlapping windows, handed off in both directions; as it predicts no visibility, a point counts as occluded when it projects outside the image or more than 10\% behind its own depth.
TAPVid-3D's ADT and DriveTrack (Waymo) subsets draw on datasets common in training geometry foundation models~\cite{wang2025vggt,lin2025da3,wang2026vggtomega,zhang2026d4rt}; we ensure that no 3D point tracks from the evaluated scenes are used in training.

\subsection{Long-Video Tracking on PointOdyssey}
\label{sec:supp_po_long}
All 13 test sequences~\cite{zheng2023point}, of 1,149 to 4,325 frames, are input and scored in full at every annotated frame.
Queries are up to 384 points per sequence from the released query pool, visible in the first frame and moving more than 0.10\,m over the sequence, so that the evaluation measures motion rather than static structure; they are selected independently of any prediction.
Every method receives RGB only, without ground-truth intrinsics, poses, or geometry, and outputs a 3D trajectory and visibility for every query at every annotated frame.
Metrics are the official TAPVid-3D 3D-AJ, APD$_{\mathrm{3D}}$, and OA, averaged over sequences after one isotropic median scale per sequence.
Throughput is the 29,799 test frames divided by the summed end-to-end inference time, including geometry estimation but not model loading or data I/O, with all methods on the same GPU and in their released settings.

CoTracker3~\cite{karaev2025cotracker3} runs in its released online mode, lifted with VGGT-$\Omega$~\cite{wang2026vggtomega} depth, poses, and intrinsics estimated in overlapping 512-frame windows.
Point4D~\cite{jeon2026point4d} uses its released long-video inference with 64-frame chunks overlapping by 16 frames.
TrackEverything~\cite{jain2026trackeverything} uses its released sparse-query long-sequence inference, with memory compression and internal VGGT-$\Omega$ geometry in 60-frame windows; on \texttt{ani2}, it does not complete with its 0.08\,m static-memory voxel, so we coarsen the voxel to 0.16\,m.
We verified that Point4D and TrackEverything reproduce their published results in their native short settings, so these scores reflect extending them to full-length videos.

\method encodes frames $0,k,2k,\dots$ and the final frame, with $k=\max(1,\lceil (T-1)/(B-1)\rceil)$ for an encoder budget of $B=256$ frames.
It maps a sequence's timestamps linearly to $[-16,0]$\,s, a range seen in training, by $t'=16\,(t-t_T)/(t_T-t_1)$, which changes only the input times, not the weights.
It needs no intrinsics and predicts 3D trajectories directly, without lifting.

\subsection{Video Depth and Camera Pose}
\label{sec:supp_geometry}
Depth is the $z$ coordinate of same-time queries at every pixel.
Aligned depth fits one scale and shift per sequence, and metric depth is evaluated without alignment.
\method's depth and pose come from a single forward pass over all frames of each sequence.
Sintel~\cite{butler2012sintel}, Bonn~\cite{palazzolo2019refusion} depth, and TUM-dynamics~\cite{sturm2012tum} pose follow the $\pi^3$~\cite{wang2025pi3} protocols.
TUM-dynamics depth uses the same 90 frames per sequence with the nearest-in-time Kinect depth map, and Bonn pose uses the 110 frames of its depth protocol, with the motion-capture trajectory converted from the marker to the camera using the dataset's published calibration.
PD4D~\cite{vanhoorick2024gcd} uses its 57 test scenes of 50 frames at 10\,Hz, with depth on three cameras per scene and pose on the front camera.
Aligned trajectories use a similarity (Sim(3)) alignment and metric trajectories a rigid (SE(3)) alignment, so translation scale must be predicted.
Relative pose errors are computed between consecutive frames.
SpatialTrackerV2~\cite{xiao2025spatialtrackerv2} predicts depth and poses with its Front model in one pass over each clip, without its offline bundle adjustment, as no other method uses one.

\subsection{Depth Along Rays at Any Time}
\label{sec:supp_lidar}
We use the Boreas~\cite{burnett2023boreas} test sequences except one, in which heavy snow blinds most of the camera-facing LiDAR.
The evaluation needs only RGB, raw returns with their timestamps, and the fixed LiDAR-to-camera extrinsics.
Returns are used as recorded, without motion compensation, so each one is ground truth for its own time.
Each sequence is split into 30 segments, each contributing a 32-frame clip at 5\,Hz, and we score the clips in which the vehicle is moving.
A return measured at $t_r$, the sweep timestamp plus its per-point offset, is mapped into the camera at $t_r$ by the extrinsics and projected to $(u_r,v_r)$, and \method is queried with $(u_r,v_r,t_r,t_r)$, the camera ray at the return's own time.
Depth Anything 3~\cite{lin2025da3}, the giant metric model, and VGGT-$\Omega$~\cite{wang2026vggtomega} run on the same 32 frames in two variants.
The direct variant reads the nearest frame's depth at $(u_r,v_r)$.
The compensated variant interpolates the method's own camera poses to $t_r$ on SE(3), moves the return from the camera at $t_r$ into the nearest frame's camera, reads the depth there, and moves the prediction back.
Depth is scored by AbsRel per return after one median scale per clip, binned by the absolute offset from the nearest input frame in 25\,ms bins up to 100\,ms.
Boreas cameras run close to phase-locked with the LiDAR, so a return's offset correlates with its image column; to isolate the offset, the per-bin errors are estimated jointly with an additive term for each clip and image-column band.
\method's error stays nearly flat, from 0.145 to 0.146, and is below the frame-time baselines in every offset bin (\cref{fig:motion_compensation}c).
Without this adjustment, per-bin means fluctuate with the image regions each bin samples, but the baselines still degrade from the first to the last bin and \method stays lowest in every bin.
Unaligned and pooled over all returns, metric AbsRel is 0.204 for \method, 0.336 for Depth Anything 3, and 0.333 with compensation.

\subsection{TAPVid-3D-Future}
\label{sec:supp_tapvid3d_future}
TAPVid-3D-Future is built from the minival videos of the ADT, DriveTrack, and Panoptic Studio subsets of TAPVid-3D~\cite{koppula2024tapvid3d} that have enough moving tracks, selected independently of any prediction.
From each, one 3\,s clip is split at its midpoint into 1.5\,s of RGB history and a 1.5\,s future, whose frames, tracks, and camera poses are withheld from every method.
Targets are the ground-truth 3D positions of the query points every 0.1\,s after the cutoff, in the last observed camera, and errors are ADE, the mean over the 15 future steps, and FDE, the error at 1.5\,s, in centimeters without alignment.
Query points are subsampled from the tracks of moving objects and queried at their pixels in the last observed frame.
Every method receives only the RGB history, without ground-truth intrinsics, poses, or geometry.
Static holds the Depth Anything 3~\cite{lin2025da3} positions of the query points at the last observed frame, and constant velocity continues their TrackCraft3R~\cite{nam2026trackcraft3r} tracks with a least-squares velocity over the last observed 0.5\,s.
Video generation conditions Wan2.1-VACE~\cite{jiang2025vace,wan2025wan} on the last 1.25\,s of the history and generates the next 1.5\,s.
As in MotionForesight~\cite{bharadhwaj2026motionforesight}, Depth Anything 3 then runs over the history and generated frames, and TrackCraft3R tracks the query points through them.
MolmoMotion~\cite{zhang2026molmomotion} uses its released model without language conditioning, as in MotionForesight; its history is the last three frames at 15\,Hz, with each query's past 3D positions taken from its Depth Anything 3 and TrackCraft3R track.
MotionForesight, as in its own evaluation, uses the last 7 observed frames at 10\,Hz with Depth Anything 3 geometry.

\begin{table*}[t]
    \centering
    \caption{\textbf{Future camera pose} 0.1--1.5\,s ahead, metric and unaligned, on TAPVid-3D-Future (DriveTrack, ADT) and PD4D-Future. tADE/tFDE: average/final translation error (cm); rADE/rFDE: average/final rotation error ($^\circ$). Static holds the last observed pose, constant velocity extrapolates the Depth Anything 3~\cite{lin2025da3} trajectory with an SE(3) twist fitted over the last 0.5\,s, and video gen.\,+\,pose runs Depth Anything 3 over the history and future frames generated as in \cref{tab:forecasting}. Best shaded dark, second light.}
    \label{tab:supp_future_pose}
    \scriptsize
    \setlength{\tabcolsep}{2pt}
    \begin{tabular*}{\textwidth}{@{\extracolsep{\fill}}l*{12}{c}@{}}
        \toprule
        & \multicolumn{4}{c}{DriveTrack} & \multicolumn{4}{c}{ADT} & \multicolumn{4}{c}{PD4D-Future} \\
        \cmidrule(lr){2-5}\cmidrule(lr){6-9}\cmidrule(lr){10-13}
        Method & tADE & tFDE & rADE & rFDE & tADE & tFDE & rADE & rFDE & tADE & tFDE & rADE & rFDE \\
        \midrule
        Static & 285.1 & 539.3 & 1.47 & 2.52 & 17.6 & \snd{31.7} & \snd{11.74} & \snd{20.41} & 375.3 & 701.5 & 2.58 & 4.59 \\
        Const.\ velocity & \snd{44.1} & \snd{90.5} & \snd{0.75} & \snd{1.24} & \snd{16.5} & 34.8 & 13.99 & 28.72 & \snd{57.1} & \snd{115.6} & \snd{1.36} & 2.94 \\
        Video gen.\,+\,pose & 83.5 & 175.0 & 1.73 & 3.39 & 24.1 & 40.2 & 12.53 & 22.87 & 255.3 & 432.7 & 1.37 & \snd{2.85} \\
        \midrule
        \textbf{\method{}} (forecast) & \fst{19.2} & \fst{49.3} & \fst{0.65} & \fst{0.86} & \fst{16.4} & \fst{31.1} & \fst{11.40} & \fst{20.27} & \fst{27.2} & \fst{59.9} & \fst{1.27} & \fst{2.41} \\
        \bottomrule
    \end{tabular*}
\end{table*}

\begin{figure*}[t]
\centering
\includegraphics[width=\linewidth]{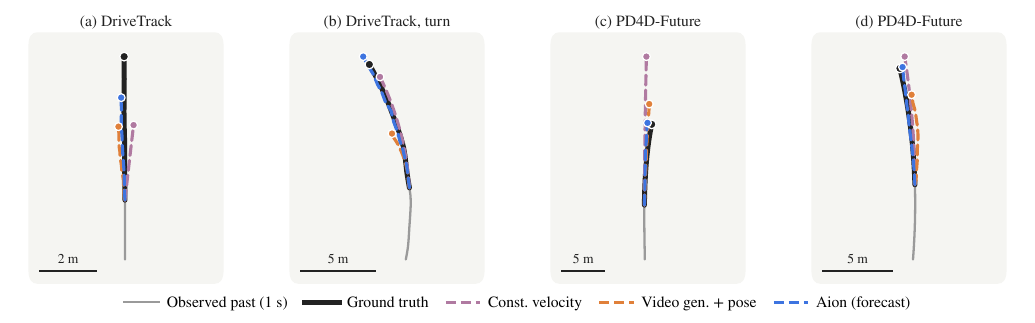}
\caption{\textbf{Future camera pose}, top-down and metric, over the 1.5\,s future. (a) The DriveTrack clip with the median camera displacement and (b) the one with the largest heading change; (c, d) two PD4D-Future clips, while \cref{tab:supp_future_pose} averages over all clips. Each panel is rotated so that the last observed 0.5\,s of travel points up; ground truth is solid, forecasts are dashed, and dots mark where trajectories end.}
\label{fig:supp_future_pose}
\end{figure*}

\setcounter{topnumber}{1} %
\section{Additional Experiments}
\label{sec:supp_experiments}
We evaluate the future depth and camera pose that \method forecasts, quantitatively and qualitatively, and ablate the spacetime encodings of the model.

\subsection{Future Depth and Camera Pose}
\label{sec:supp_future_pose_depth}
\label{sec:supp_future_geometry}
\label{sec:supp_future_depth_protocol}
Beyond future point tracks (\cref{tab:forecasting}), \method also forecasts, at any future time, the camera pose, by querying its relative-pose head, and the depth along any ray of the last observed camera.
In addition to TAPVid-3D-Future, we build PD4D-Future from the 57 ParallelDomain-4D~\cite{vanhoorick2024gcd} test scenes, observing the first 3.4\,s of the front camera and forecasting the next 1.5\,s, with ground-truth poses and dense depth.
We compare against three baselines that build on Depth Anything 3~\cite{lin2025da3}, which is metric and needs no calibration.
Static holds the last observed pose or depth.
Constant velocity extrapolates the past camera trajectory with a velocity fitted over the last 0.5\,s; for depth, which a camera warp would leave unchanged in the last observed camera, it instead moves each point with a velocity fitted to its TrackCraft3R track, as in \cref{tab:forecasting}.
Video generation, as in MotionForesight, runs Depth Anything 3 over the history and future frames generated as in \cref{tab:forecasting}.

\paragraph{Future camera pose.}
\Cref{tab:supp_future_pose,fig:supp_future_pose} report the camera pose up to 1.5\,s ahead, in metric scale.
On both driving benchmarks, where vehicle motion is smooth and follows the road, \method has the lowest translation error, nearly halving the final error of constant-velocity extrapolation (49 vs.\ 91\,cm on DriveTrack, 60 vs.\ 116\,cm on PD4D-Future), and its rotation error is also the lowest.
Extrapolation compounds errors in the estimated past motion, and video generation recovers the direction of motion but undershoots its extent.
On ADT, the wearer's head motion is abrupt and largely unpredictable at 1.5\,s; extrapolation overshoots in rotation, while \method stays close to the static prior and has the lowest final error.
Panoptic Studio is omitted, as its cameras are fixed.

\paragraph{Future depth.}
Each query asks for the depth of the nearest surface along a ray of the last observed camera, held fixed, at a future time $t$.
\method is supervised in this camera (\cref{sec:supp_forecast_sup}) and answers with a query on the ray at $t_{\mathrm{src}}=t_{\mathrm{tgt}}=t$.
For ground truth, the depth map of each future frame is moved into that camera with ground-truth poses and z-buffered onto its pixels, so no forecast pose is involved.
\Cref{tab:supp_future_depth_cobs} scores depth on every fourth pixel in each direction (19{,}200 per frame), as tracking every pixel with TrackCraft3R is prohibitively slow, and only on pixels that all methods cover; regions that become visible only outside the last observed field of view have no ray in that camera and are not scored.
\method is the most accurate at every horizon, with 0.115 metric AbsRel at 1\,s against 0.209 for the static baseline.
Video generation renders a complete future frame but is far off in metric scale.

\begin{table}[t]
\centering
\caption{\textbf{Future depth on PD4D-Future}, in the last observed camera. Metric AbsRel and $\delta_1$ (\%) without alignment, up to 80\,m, at 0.5, 1.0, and 1.5\,s after the last observed frame. Static holds the last observed Depth Anything 3~\cite{lin2025da3} depth, constant velocity moves each of its points along its TrackCraft3R~\cite{nam2026trackcraft3r} track as in \cref{tab:forecasting}, and video gen.\,+\,depth runs Depth Anything 3 on generated future frames. Best shaded dark, second light.}
\label{tab:supp_future_depth_cobs}
\scriptsize
\setlength{\tabcolsep}{2.5pt}
\begin{tabular*}{\columnwidth}{@{\extracolsep{\fill}}l*{6}{c}@{}}
\toprule
 & \multicolumn{2}{c}{0.5\,s} & \multicolumn{2}{c}{1.0\,s} & \multicolumn{2}{c}{1.5\,s} \\
\cmidrule(lr){2-3}\cmidrule(lr){4-5}\cmidrule(lr){6-7}
Method & AbsRel$\downarrow$ & $\delta_1\uparrow$ & AbsRel$\downarrow$ & $\delta_1\uparrow$ & AbsRel$\downarrow$ & $\delta_1\uparrow$ \\
\midrule
Static & \snd{0.195} & \snd{80.2} & \snd{0.209} & \snd{75.5} & \snd{0.226} & \snd{72.7} \\
Const.\ velocity & \snd{0.195} & 79.1 & 0.239 & 69.3 & 0.291 & 61.0 \\
Video gen.\,+\,depth & 0.586 & 37.4 & 0.599 & 36.6 & 0.649 & 34.9 \\
\textbf{\method{}} (forecast) & \fst{0.103} & \fst{94.1} & \fst{0.115} & \fst{92.1} & \fst{0.137} & \fst{90.7} \\
\bottomrule
\end{tabular*}
\end{table}

\begin{table}[t]
    \centering
    \caption{\textbf{Spacetime encoding ablation.} Rows toggle relative $(u,v)$ and temporal ($t$) RoPE~\cite{su2024roformer} in the query decoder, with the reduced recipe of \cref{tab:continuous_ablation}, whose continuous-time row is the last row. Tracking and depth, the decoder's outputs, average the same clips and benchmarks as there.}
    \label{tab:architecture_ablation}
    \scriptsize
    \setlength{\tabcolsep}{2.5pt}
    \begin{tabular*}{\columnwidth}{@{\extracolsep{\fill}}cc*{4}{c}@{}}
        \toprule
        \multicolumn{2}{c}{RoPE} & \multicolumn{2}{c}{Tracking (3D-AJ $\uparrow$)} & \multicolumn{2}{c}{Depth (AbsRel $\downarrow$)} \\
        \cmidrule(lr){1-2}\cmidrule(lr){3-4}\cmidrule(lr){5-6}
        $(u,v)$ & $t$ & Aligned & Metric & Aligned & Metric \\
        \midrule
        --         & --         & 17.8 & 13.3 & .129 & .109 \\
        \checkmark & --         & \snd{19.9} & \snd{14.3} & \snd{.085} & \snd{.088} \\
        --         & \checkmark & 18.5 & 14.0 & .096 & .108 \\
        \checkmark & \checkmark & \fst{20.0} & \fst{15.1} & \fst{.077} & \fst{.079} \\
        \bottomrule
    \end{tabular*}
\end{table}

\subsection{Spacetime Encoding Ablation}
\label{sec:supp_rope_ablation}
\Cref{tab:architecture_ablation} ablates the relative encodings of the query decoder, $(u,v)$ and temporal RoPE, with the reduced training recipe and evaluation protocol of \cref{tab:continuous_ablation}.
As there, it focuses on the geometry and motion that the decoder outputs, evaluated by tracking and depth.

Together, the two improve every metric, raising 3D-AJ by 2.2 points aligned and 1.8 metric and lowering depth AbsRel by 40\% aligned and 28\% metric.
$(u,v)$ RoPE alone gives most of the tracking gain ($+$2.1 and $+$1.0 3D-AJ).
Temporal RoPE alone mainly helps geometry, lowering aligned AbsRel by 26\%, while tracking and metric depth change little.
The two are complementary, as temporal RoPE added to $(u,v)$ RoPE further lowers AbsRel by 9\% aligned and 10\% metric.

The decoder still works without relative encodings, as absolute timestamps and the query encodings specify which point and times each query asks for.
Unlike the heads of feed-forward reconstruction models, which read out each frame's own tokens, the decoder must find the queried point among tokens from all frames.
Relative RoPE gives its cross-attention the same spacetime geometry as the encoder's attention, so a query attends to tokens by their offset from its pixel and time.
Locating the query's pixel matters for both outputs, consistent with $(u,v)$ RoPE giving most of the gains in tracking and depth.

\section{Qualitative Results}
\label{sec:supp_qual}
\Cref{sec:supp_qual_recon} compares \method with 3D reconstruction models, and \cref{sec:supp_qual_4d} shows its 4D reconstruction and tracking across diverse unseen scenes. All examples come from one model, and the supplementary video shows more of them in motion.

\subsection{Comparison with 3D Reconstruction Models}
\label{sec:supp_qual_recon}
We compare \method with VGGT-$\Omega$, $\pi^3$, and Depth Anything 3 on dynamic scenes in the wild (\cref{fig:supp_recon_wild}) and on benchmark sequences of \cref{sec:supp_geometry} against ground truth (\cref{fig:supp_recon_bench}), all from the same frames in one pass.
The baselines reconstruct the frames as a set of views, predicting each frame's depth and camera but not how points move between frames, so with little parallax, repetitive texture, or many moving objects, they can confuse object and camera motion, flatten depth, or break moving objects apart.
\method instead models how each point moves through time, so it follows each moving object through the clip and separates its motion from the camera's.
In the surf scene, with little parallax over repetitive water, the baselines attribute the sail's motion to the camera, moving their cameras along a path and compressing the sail's path, while \method keeps its cameras together and follows the sail.
Depth Anything 3 flattens the gold-fish aquarium, and in the crowded dancing scene the baselines break the dancers apart, most visibly the one nearest the camera, while \method reconstructs each as one body at each time.
In the dance-twirl scene, the baselines also scatter fragments of the dancer, for example at the raised arm close to the camera, which \method reconstructs cleanly.
On Bonn, VGGT-$\Omega$ and Depth Anything 3 smear the balloon across the far wall, and on Sintel, \method's characters are the closest to ground truth.

\begin{figure*}[t]
    \centering
    \input{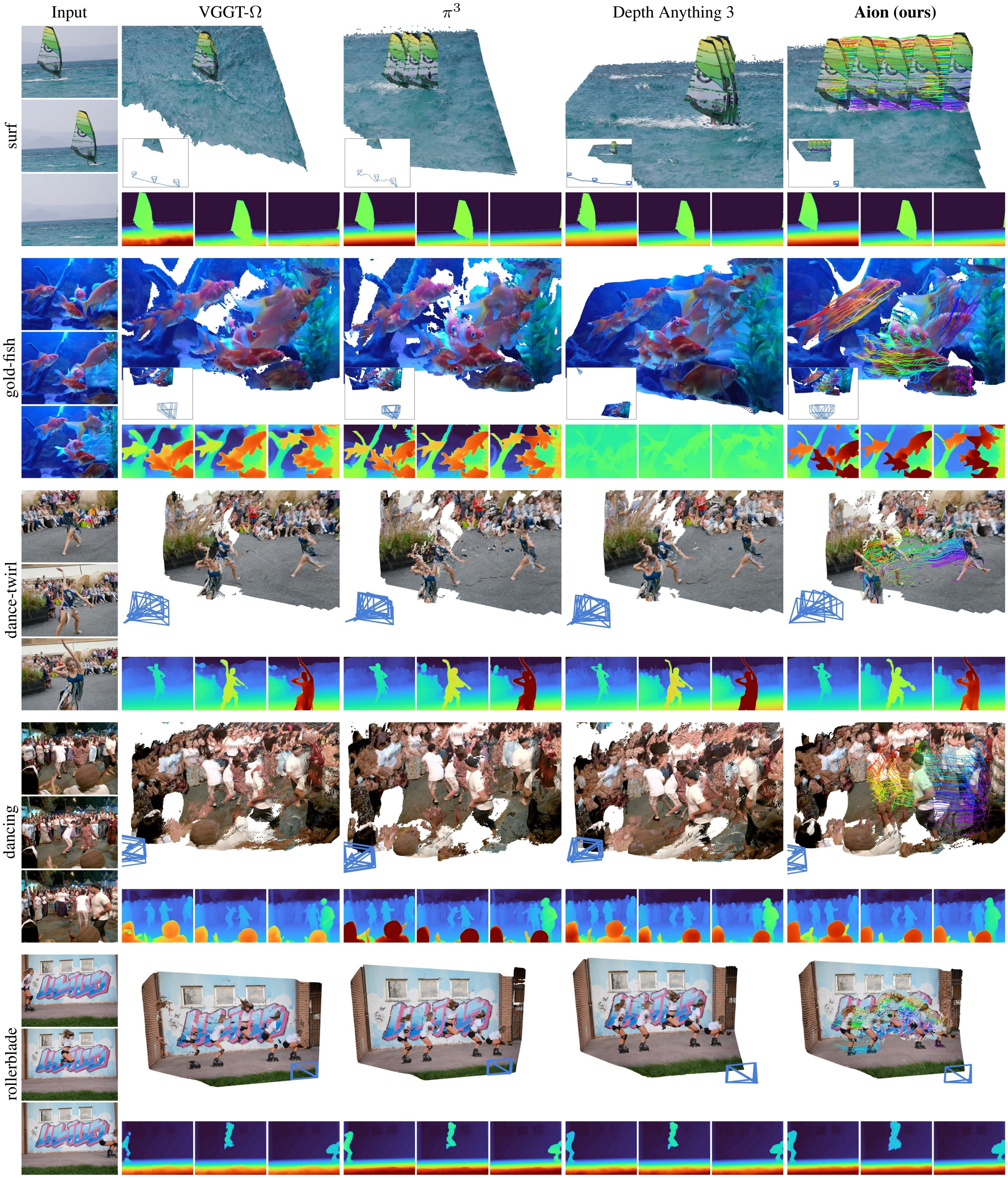}
    \caption{\textbf{Comparison with 3D reconstruction models on dynamic scenes in the wild.} Each method's depth, intrinsics, and poses are composed into one reconstruction, shown with its cameras (insets: far-off cameras) and moving objects at five times, with depth at the three input frames below. \method's 3D tracks, which the others do not predict, are colored per track. With little parallax, repetitive texture, or many moving people, the baselines attribute object motion to the camera (surf), flatten the scene (gold-fish), or break moving people apart (dancing), while \method, which follows each point through time, separates object motion from the camera's and reconstructs moving objects cleanly at each time.}
    \label{fig:supp_recon_wild}
\end{figure*}

\begin{figure*}[t]
    \centering
    \input{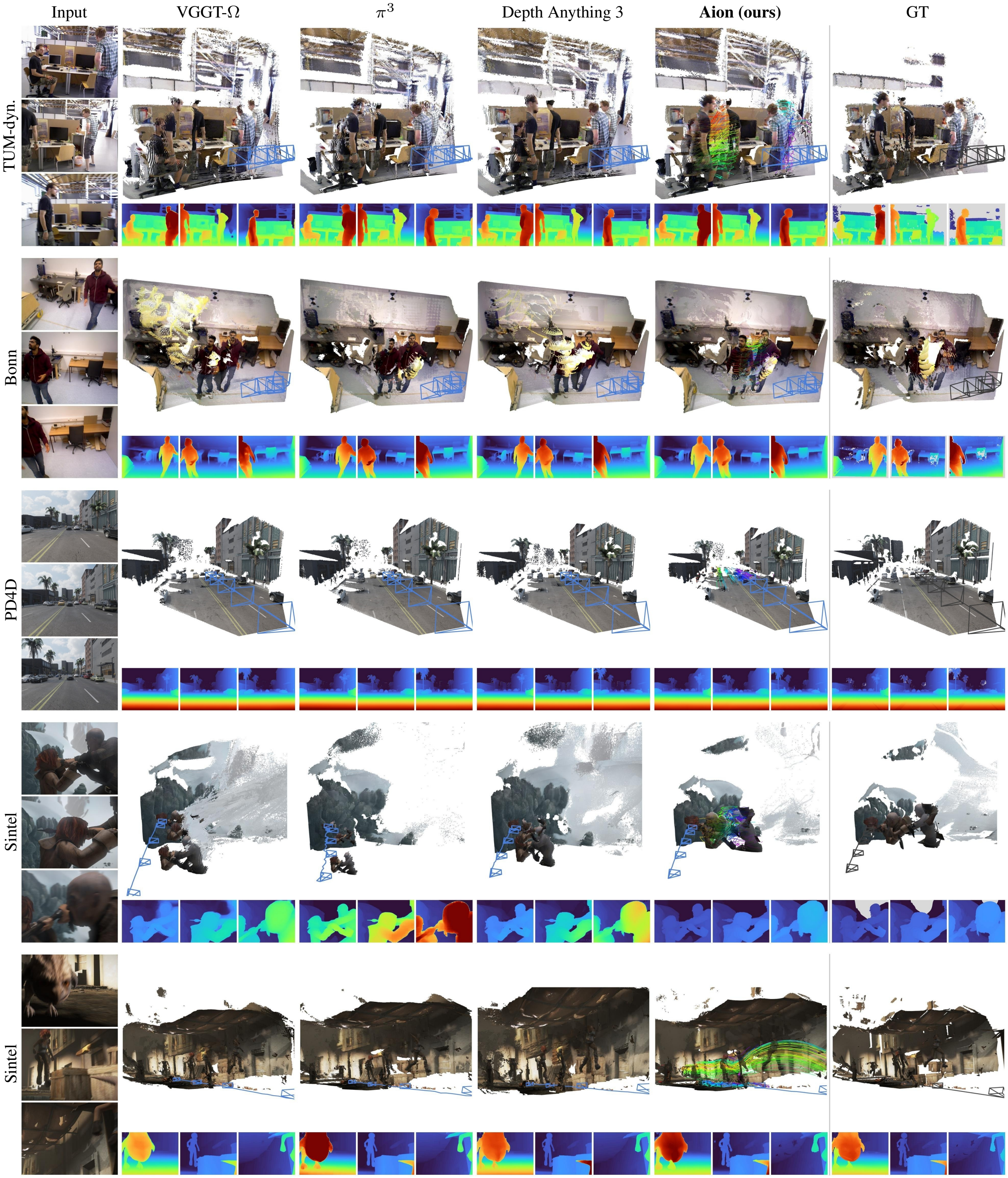}
    \caption{\textbf{Comparison on video depth and pose benchmarks}, on TUM-dynamics, Bonn, PD4D, and two Sintel sequences, laid out as \cref{fig:supp_recon_wild}, with ground truth (right) from ground-truth depth and poses. Each method is aligned to ground truth by its camera trajectory, so depth errors appear as misplaced geometry. The largest differences are on moving objects, and over the full TUM-dynamics, Bonn, and Sintel benchmarks, \method's camera trajectories are the closest to ground truth (\cref{tab:geometry}).}
    \label{fig:supp_recon_bench}
\end{figure*}

\subsection{4D Reconstruction and Tracking}
\label{sec:supp_qual_4d}
\Cref{fig:supp_4d_gallery} extends \cref{fig:recon_comparison} to more diverse scenes in the wild~\cite{pont2017davis,ravi2025sam2}.
Because every point is followed through time, each moving object is reconstructed cleanly at each time, with the static scene and cameras recovered around it; where the camera follows the motion (the soapbox, the snowboarder, the turning car), the background stays in place while the object moves along its path.
The tracks follow the swing's arc, the motorcycle through its smoke, and the breakdancer's spins in the crowd.

\begin{figure*}[t]
    \centering
    \includegraphics[width=16.77cm]{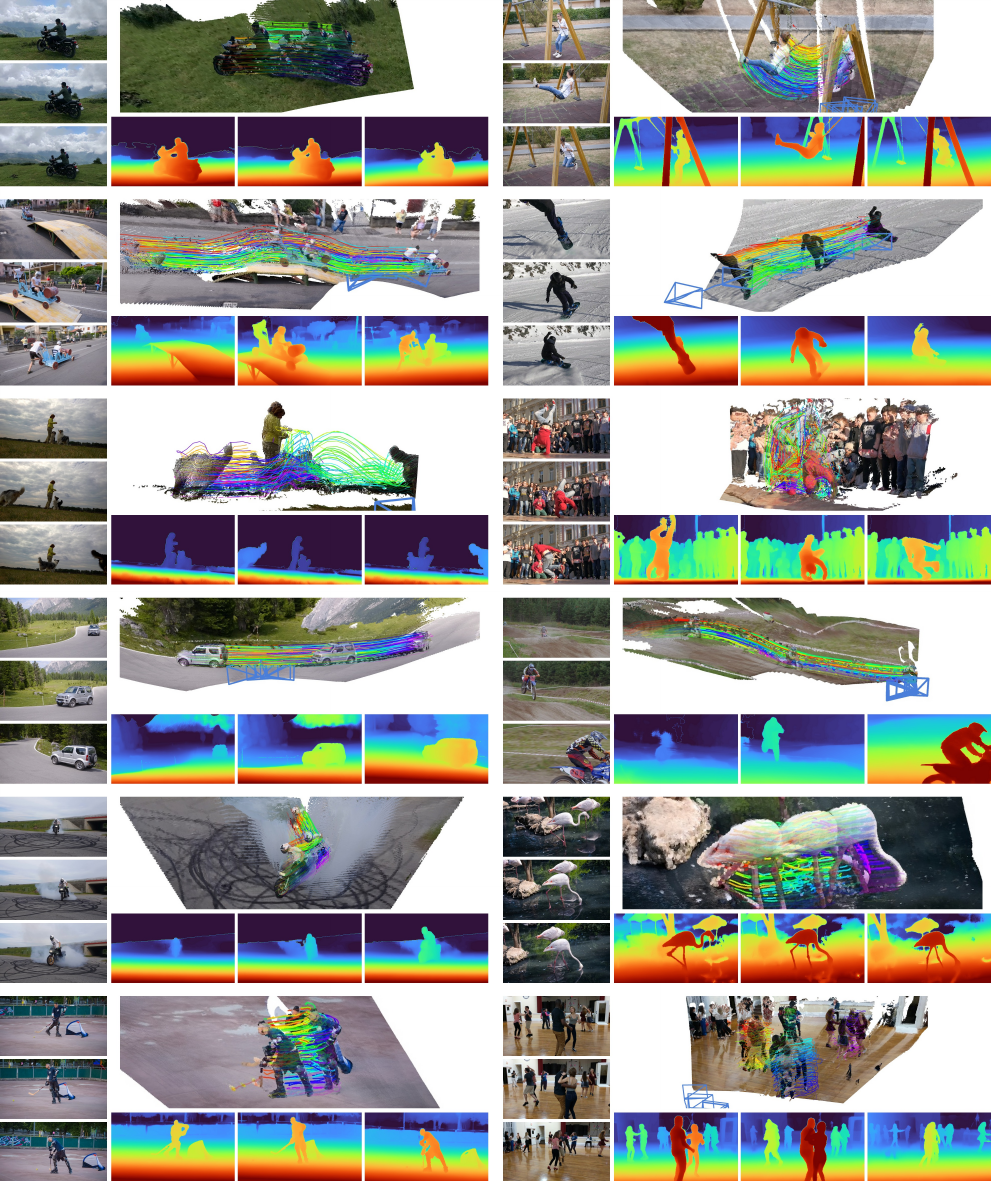} %
    \caption{\textbf{4D reconstruction and tracking in the wild.} For each scene, left: the first, middle, and last input frame; right: \method's reconstruction from all frames, with the moving object at five times and its 3D tracks over the full clip (one color per track) and cameras where in view; below, its depth at the three input frames. The scenes span people, vehicles, and animals in fast and articulated motion, often filmed by a moving camera, in unseen videos with unknown intrinsics, each processed in one forward pass.}
    \label{fig:supp_4d_gallery}
\end{figure*}
\FloatBarrier

\ifsupprefsonly
\clearpage
{
    \small
    \bibliographystyle{ieeenat_fullname}
    \bibliography{main}
}
\fi

\end{document}